\documentclass[sigconf]{acmart}

\copyrightyear{2027}
\acmYear{2027}
\setcopyright{cc}
\setcctype{by}
\acmConference[KDD '27]{Proceedings of the 33rd ACM SIGKDD Conference on Knowledge Discovery and Data Mining V.1}{August 01--05, 2027}{San Jose, CA, USA}
\acmBooktitle{Proceedings of the 33rd ACM SIGKDD Conference on Knowledge Discovery and Data Mining V.1 (KDD '27), August 01--05, 2027, San Jose, CA, USA}
\acmDOI{10.1145/3862868.3871184}
\acmISBN{979-8-4007-3134-1/2027/08}

\makeatletter\let\Bbbk\@undefined\makeatother
\usepackage[T1]{fontenc}
\usepackage[utf8]{inputenc}
\usepackage{microtype}
\usepackage{graphicx}
\usepackage{booktabs}
\usepackage{amsmath}
\usepackage{array}
\usepackage{tabularx}
\usepackage{siunitx}
\usepackage[capitalize]{cleveref}
\usepackage{subcaption}
\usepackage{float}
\usepackage{xcolor}
\crefname{theorem}{Proposition}{Propositions}
\Crefname{theorem}{Proposition}{Propositions}
\crefname{proposition}{Proposition}{Propositions}
\Crefname{proposition}{Proposition}{Propositions}

\graphicspath{{figures/}}

\newcommand{\model}{\textsc{RouteNAM}}
\newcommand{\basemodel}{\textsc{RouteNAM-Base}}
\newcommand{\softplus}{\operatorname{softplus}}
\newcommand{\E}{\mathbb{E}}
\newcommand{\KL}{\operatorname{KL}}
\newcommand{\Var}{\operatorname{Var}}

\newcommand{\best}[1]{\textbf{#1}}
\newcommand{\sd}[1]{{\tiny\,$\pm$#1}}
\newcommand{\refcell}[1]{\textcolor{black!62}{#1}}
\def\suppdestination S#1\relax{section.#1}
\newcommand{\supp}[1]{\href{https://julianteusch.github.io/assets/projects/routenam/downloads/kdd2027-v1/supplement.pdf\#nameddest=\suppdestination#1\relax}{Supplementary Section~#1}}

\title{\model: Source-Attributed Additive Probabilistic Forecasting on Dynamic Graphs}

\author{Julian Teusch}
\email{julian.teusch@tu-clausthal.de}
\affiliation{%
  \institution{Clausthal University of Technology}
  \city{Clausthal-Zellerfeld}
  \country{Germany}
}
\author{Sören Schleibaum}
\email{so.schleibaum@gmail.com}
\affiliation{%
  \institution{Clausthal University of Technology}
  \city{Clausthal-Zellerfeld}
  \country{Germany}
}
\author{Monika Sester}
\email{monika.sester@ikg.uni-hannover.de}
\affiliation{%
  \institution{Leibniz University Hannover}
  \city{Hannover}
  \country{Germany}
}
\author{Sven Hartmann}
\email{sven.hartmann@tu-clausthal.de}
\affiliation{%
  \institution{Clausthal University of Technology}
  \city{Clausthal-Zellerfeld}
  \state{Lower Saxony}
  \country{Germany}
}
\renewcommand{\shortauthors}{Julian Teusch, Sören Schleibaum, Monika Sester, and Sven Hartmann}

\begin{document}

\begin{abstract}
Forecasts on dynamic graphs, such as taxi pickups in city zones, air quality at monitoring stations, or electricity load, often feed decisions that depend on the full forecast distribution, not only on its
mean. Users need to know which historical information the model used and how it shaped
the distribution. Graph neural forecasters mix past observations into encoded states. Attention
weights alone do not reveal whether the selected information raised the expected value or narrowed the spread. We introduce \model{}, a
probabilistic graph forecaster whose explanation is part of its computation. It forecasts through a small number of
learned concepts: each concept selects encoded past states of the graph with explicit probabilities, summarizes
them in a scalar with its own uncertainty, and maps that scalar to separate effects on the parameters of the forecast distribution,
such as its mean and spread. In a New York taxi forecast, one concept that
draws on the zone's encoded state four hours before the forecast hour narrows the spread while barely changing the expected
demand, which attention weights alone could not reveal. Among models that learn predictive distributions, \model{} achieves the best continuous ranked
probability score (CRPS) on ten of eleven datasets. On all three datasets tested, removing the encoded states it ranks highest degrades the
CRPS of the explained forecast more than removing matched control states.
\end{abstract}



\maketitle

\begin{figure*}[!t]
  \centering
  \includegraphics[width=\textwidth]{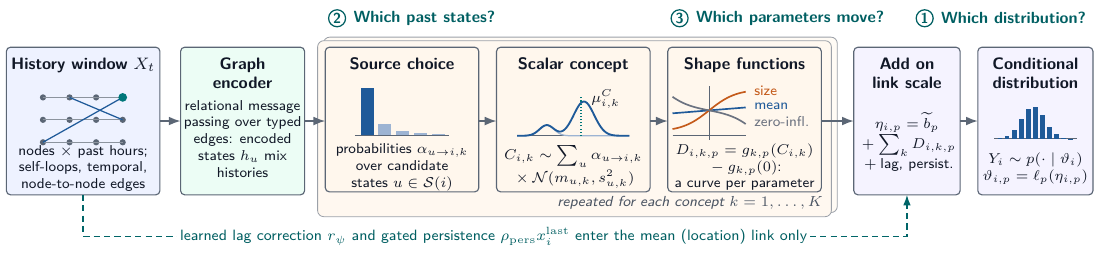}
  \caption{\textbf{How \model{} builds a forecast and its report (left to right).} A graph encoder turns
  the history window \(X_t\) into encoded states \(h_u\), one per node and past time step. For each target
  \(i\) and concept \(k\), the source choice assigns probabilities \(\alpha_{u\to i,k}\) to candidate states
  \(u\in\mathcal S(i)\) (Q2); these probabilities weight Gaussian components into the distribution
  of one scalar concept \(C_{i,k}\). One shape function \(g_{k,p}\) per likelihood parameter \(p\) maps the
  concept to a signed link-scale contribution \(D_{i,k,p}\) (Q3). These terms, the intercept, and,
  on the mean (location) predictor only, the lag correction and persistence term (dashed) add up to the link-scale predictor
  \(\eta_{i,p}\), which inverse link functions turn into the parameters \(\vartheta_i\) of the conditional
  distribution (Q1). The posterior predictive distribution averages this distribution over the joint
  variational posterior of latent routes, concepts, and network weights. Details in \Cref{sec:method,sec:interpretability_uncertainty};
  small plots are schematic.}
  \Description{Flow diagram from left to right: history window, graph encoder, a block repeated for each
  concept with source choice, scalar concept, and shape functions, then addition on the link scale and the
  conditional distribution. A dashed path from the history window to the addition step carries the lag
  correction and gated persistence. Three numbered questions label the source choice, the shape functions,
  and the conditional distribution.}
  \label{fig:architecture}
\end{figure*}

\section{Introduction}

Many forecasting tasks are posed on dynamic graphs: nodes are city zones, bike-share stations, air-quality monitoring stations, or electricity load series; edges are origin--destination flows, geographic proximity, or correlations between series; and the task is to
forecast the next value at each node. In shared mobility, one common task is to forecast local
demand \cite{Teusch_2023}. Consider a taxi operator forecasting next-hour pickups in a city
zone. The expected count alone does not describe the uncertainty of demand. A useful forecast answers
three questions (\Cref{fig:architecture}). \textbf{(Q1)} Which
distribution should be expected: its mean, its spread, and, for counts, the probability of a zero count?
\textbf{(Q2)} Which encoded states did the model draw on: recent or earlier states of the zone itself,
or states of connected zones? \textbf{(Q3)} How did the resulting concepts affect the distribution:
did they raise the expected count, widen or narrow the spread, or change the probability of a zero count?

Existing models answer these questions separately. Deep spatio-temporal forecasters are
accurate
\cite{wu2019graphwavenet,bai2020agcrn,liu2023staeformer},
and probabilistic variants answer Q1, but each hidden state mixes the histories of many nodes and
hours. Attention weights answer part of Q2, how much each past state was
used, but not Q3: a weight says neither which distribution parameter moved nor in which direction
\cite{jain-wallace-2019-attention,wiegreffe-pinter-2019-attention}. Additive distributional regression
answers Q3: generalized additive models for location, scale, and shape (GAMLSS) and their neural version
(NAMLSS) give one signed effect per input and parameter, but over predefined input features
rather than over past graph states selected for each target \cite{rigby2005gamlss,thielmann2024namlss}.
Post-hoc explainers such as GNNExplainer learn masks after training
\cite{ying2019gnnexplainer}, so their output is not the computation that produced
the forecast. The challenge is thus to connect \emph{where} information comes
from to \emph{how} it acts on each parameter of the forecast distribution, inside one forward pass and
while keeping the accuracy of a graph encoder.

\model{} does this through a small number \(K\) of \emph{concepts}, each a scalar
latent variable inferred per target. For each target and
concept, the model takes three steps. First, it assigns explicit probabilities to the encoded states connected to the target, that is,
the target state, earlier states of the same node, and the latest states of connected nodes (the \emph{source choice}; Q2). Second, these probabilities are the mixture weights of the concept's distribution, so the concept
becomes one uncertain number. Third, one
univariate \emph{shape function} per likelihood parameter, as in neural additive models
\cite{agarwal2021nam}, maps the concept value to a signed
contribution, for instance to the mean, the size (inverse dispersion), or the zero-inflation
probability of a count (Q3). A \emph{lag correction}
and a \emph{persistence term} from the target's own recent values affect only the mean or location.
As in GAMLSS, all contributions are added on the unconstrained \emph{link
scale}, before inverse link functions map each sum to a valid parameter (Q1).

\model{} couples source choice and additive distributional regression through scalar latent
concepts. Its components are established, from attention and amortized variational inference \cite{kingma2014aevb} to GAMLSS and variational weights \cite{blundell2015weight}; to our knowledge, their coupling has not been proposed before. Because one scalar carries the source
choice and the concept's uncertainty and feeds the shape functions of all parameters, each concept can be traced from its selected past states through its scalar value to the parameters it moves. Additivity alone does not provide this
path. If each concept were a source-weighted combination of encoded states (a \emph{routed vector}), an
additive head would still give signed effects, but plotting each effect as a one-dimensional curve per parameter would
require choosing a direction in the vector.

We call the source probabilities, concept moments, link-scale terms, distribution parameters, and
uncertainty terms of one forecast its \emph{local report}.
Under variational training, the point entries of this report come from the \emph{posterior-mean forward pass}, which evaluates
the model at the posterior means, whereas posterior samples give its aleatoric and posterior-induced uncertainty terms and the posterior-predictive scores. A taxi forecast in \Cref{sec:case-study} shows a concept that narrows the
conditional distribution while leaving its expected count almost unchanged, which attention weights alone cannot reveal.

We evaluate on eleven real datasets (nine public), a synthetic benchmark with planted ground truth,
controlled ablations, and targeted diagnostics. In the main benchmark, \model{} achieves the lowest continuous ranked probability score (CRPS) among the compared models
that learn predictive distributions on 10 of 11 datasets (significant in a sign test) and the lowest
negative log-likelihood (NLL) on 8 (not significant; \Cref{tab:od-forecasting-full-results}).
Controlled experiments assess the contribution of individual architectural components, the predictive
relevance of attributed sources, and the stability of learned concepts across independently trained models. Reports describe the fitted
model's computation, not causal effects or validated concept meanings.

\paragraph{Contributions.}
\begin{itemize}
  \item We propose a probabilistic dynamic-graph forecaster in which each concept couples a
  source choice over target-specific encoded states, a scalar latent mixture distribution, and
  univariate shape functions on every likelihood parameter (\Cref{sec:method}).
  \item We derive a local report of source probabilities and signed concept effects that is exact
  as a link-scale decomposition at fixed weights and concept values, together with a decomposition of posterior predictive variance into aleatoric and posterior-induced components (\Cref{sec:interpretability_uncertainty}).
  \item We evaluate distributional accuracy, the cost of the concept structure, source fidelity, seed stability,
  and planted ground-truth recovery across eleven real datasets and a synthetic benchmark (\Cref{sec:results}; code in \Cref{app:reproducibility}).
\end{itemize}

\section{Related Work}
\label{sec:related_work}

\paragraph{Spatio-temporal graph forecasting.}
DCRNN, Graph WaveNet, and AGCRN combine temporal dynamics with fixed or learned graph structure
\cite{li2018dcrnn,wu2019graphwavenet,bai2020agcrn}. STAEformer and PDFormer use attention to capture
spatial and temporal dependencies \cite{liu2023staeformer,jiang2023pdformer}. In taxi demand forecasting,
grid resolution and history length determine which observations enter the model \cite{schleibaum2024design}.
GEML explicitly models origin--destination (OD) demand \cite{wang2019odgcn}. Neither these models' hidden states
nor their attention weights separate which past state was used from which distribution parameter it moved.

\paragraph{Probabilistic forecasting and distributional regression.}
DeepAR and NGBoost learn predictive distributions \cite{salinas2020deepar,duan2020ngboost}. STZINB-GNN models
sparse OD counts with a zero-inflated negative binomial graph model \cite{zhuang2022stzinbgnn},
probabilistic graph neural networks model shared-mobility flows
\cite{liang2024sharedmobilitypgnn}, and pretrained forecasters such as Chronos-2 forecast quantiles
zero-shot \cite{ansari2025chronos2}. In human motion forecasting, SPARC adds structured uncertainty
estimates to a fixed point forecaster and calibrates prediction regions using conformal prediction
\cite{hossain2026sparc}. These models address Q1 but do not show which past states shaped
the distribution. \model{} adopts the per-parameter additivity of GAMLSS and NAMLSS
\cite{rigby2005gamlss,thielmann2024namlss}, but over latent concepts inferred from encoded past states of each target.

\paragraph{Interpretable and self-explaining graph models.}
Unlike post-hoc explainers such as GNNExplainer \cite{ying2019gnnexplainer}, relational concept
bottleneck models make concepts part of the prediction itself \cite{barbiero2024rcbm}. GNAN extends generalized
additive models to graphs and explains predictions by visualizing its learned functions
\cite{bechlerspeicher2024gnan}; GMAN (graph mixing additive networks) extends this design to sparse time
series represented as graphs \cite{bechlerspeicher2025gman}. GNAN applies its functions directly to node
features and graph distances, so its explanations refer to the inputs. \model{} places its additive head
after a nonadditive graph encoder, which adds capacity but attributes forecasts to encoded states. TGIB
(temporal graph information bottleneck) explains temporal link predictions by stochastically selecting
past events \cite{seo2024tgib}. Unlike these methods, \model{} predicts a full node-level distribution and pairs it with
per-concept source probabilities and shape functions on each likelihood parameter.

\paragraph{Additive and concept-based interpretability.}
Generalized and neural additive models sum feature-wise shape functions
\cite{hastie1990gam,agarwal2021nam}. ST-NAM uses this structure to explain how input features
contribute to e-scooter demand forecasts across cities \cite{Schleibaum_2025}.
Concept bottleneck models use supervised concepts \cite{koh2020cbm}, whereas SENN can learn concepts
jointly with the predictor \cite{alvarezmellis2018senn}. CAT models interactions between concepts
derived from feature groups \cite{duong2024cat}. In contrast to ST-NAM, \model{} learns which encoded
states each concept draws on and maps the resulting scalar to a separate contribution for each
distribution parameter.

\section{Problem Formulation}
\label{sec:problem}

Let \(\mathcal{G}_t=(\mathcal{V},\mathcal{E}_t)\) be a possibly directed graph snapshot at time step \(t\).
Nodes \(v\in\mathcal V\) are the forecasting entities (grid cells, taxi zones, stations, or series);
edges encode observed OD flow, geographic proximity, or correlation between series. Node \(v\) has observed features \(x_{t,v}\), optional
static covariates \(c_v\), and optional global covariates \(\xi_t\) shared by all nodes. Given a history window of
\(T\) snapshots,
\begin{equation}
  X_t = \{\mathcal{G}_\tau, x_{\tau,\cdot}, c_\cdot, \xi_\tau\}_{\tau=t-T+1}^{t},
\end{equation}
the task is to forecast the next value \(y_{t+1,v}\) of every node, either as a point
forecast \(\hat\mu_{t+1,v}\) or as a predictive distribution with learned (variational) parameters \(\theta\),
\begin{equation}
  p_\theta(y_{t+1,v}\mid X_t), \qquad v\in\mathcal V .
  \label{eq:predictive_distribution}
\end{equation}

We call a pair \((\tau,v)\) inside the window, node \(v\) at time \(\tau\), a \emph{node-time state}.
Each forecast, or
\emph{target}, is indexed by the latest observed state of its node, the \emph{target state} \(i=(t,v)\); its
candidate states are the encoded states with an input-graph edge into it (\Cref{sec:source-choice}). We write
\(y_i=y_{t+1,v}\) for its label and \(X_i=X_t\) for its window. Lags count back from the forecast hour \(t+1\): state
\((\tau,v)\) lies \(t+1-\tau\) hours before it, so the target state itself has lag 1\,h and the oldest
state lag \(T\)\,h. Count targets (pickups per node) use negative binomial
(NB) or zero-inflated NB (ZINB) distributions; continuous targets use Gaussian or Student-\(t\)
distributions. OD experiments use \(T=4\) hourly time steps, sensor and energy experiments \(T=12\).
The supplementary material is available at \url{https://julianteusch.github.io/projects/routenam/}. Notation is summarized in \supp{S1}.

\section{Method}
\label{sec:method}

This section describes how \model{} computes a forecast; \Cref{sec:interpretability_uncertainty}
describes what it reports. \model{} inserts a bottleneck of \(K\) \emph{concepts} between the graph encoder and
the likelihood (\Cref{fig:architecture}). Concept \(k\) is a scalar latent variable \(C_{i,k}\) of each
target \(i\): its distribution is inferred per target, its shape functions are shared by all targets,
and its meaning is learned rather than specified in advance.

\subsection{Graph and Encoder}
\label{sec:encoder}
For a forecast issued after time \(t\), the input graph has one vertex per node-time state
\((\tau,v)\), \(\tau\in\{t-T+1,\ldots,t\}\) (a vertex is a state, a node an entity of \(\mathcal G_t\)). No future vertex is inserted. Each vertex \(j\) carries the features \(x_j\) of its state
(\supp{S3}). An edge \(e=(j,i,r)\) runs from vertex \(j\) to vertex \(i\) and has type \(r\): self-loops,
edges between nodes within a time step (directed OD flow on mobility data, geographic or correlation edges
on sensor data), and temporal edges between states of the same node (one type per time offset and direction). The edge weight \(w_e\ge0\) is
\(\max\{1,\log(1+\text{flow count})\}\) for OD flow, the dataset's edge weight for sensor edges, and one
otherwise.

The encoder starts from \(h_j^{(0)}=\operatorname{GELU}(W_{\mathrm{in}}x_j+b_{\mathrm{in}})\); each of
\(L\) residual layers \(l=0,\ldots,L-1\) then updates every vertex \(i\) from gated messages over its incoming
edges \(e=(j,i,r)\):
\begin{equation}
  \begin{aligned}
  m_e&=w_e\,\big(W_{\mathrm{msg}}h_j^{(l)}\big)\odot\sigma(\gamma_r),\\
  \zeta_i&=\big[h_i^{(l)},\bar m_i,\tilde m_i,\log(1+d_i)\big],\\
  h_i^{(l+1)}&=h_i^{(l)}+\operatorname{Dropout}\big(\operatorname{GELU}(W_{\mathrm{upd}}\zeta_i+b_{\mathrm{upd}})\big),
  \end{aligned}
  \label{eq:encoder}
\end{equation}
with message sum \(\tilde m_i=\sum_em_e\) and weighted in-degree \(d_i=\sum_ew_e\) over these edges,
weighted mean \(\bar m_i=\tilde m_i/\max(1,d_i)\), concatenation \([\cdot]\), elementwise product
\(\odot\), and logistic sigmoid \(\sigma\); \(W_{\mathrm{msg}},W_{\mathrm{upd}},b_{\mathrm{upd}},\gamma\)
are specific to layer \(l\). The relation gates \(\sigma(\gamma_r)\) are learned per-relation message scales, not
probabilities. The \emph{encoded node-time states} \(h_u=h_u^{(L)}\), or \emph{encoded states} for
short, are the inputs of the bottleneck.

\subsection{Source Choice and Concept Distribution}
\label{sec:source-choice}
The candidate \emph{routes} of target \(i\) are its incoming edges \(e=(u,i,r)\) into the target
state: its self-loop, temporal edges from earlier states of the same node, and OD-flow or sensor edges
from other nodes in the latest time step (a self route is added if a target has no incoming route). We write
\(\mathrm{src}(e)=u\) for the source state of a route, \(\mathcal R(i)\) for the set of routes, and
\(\mathcal S(i)\) for the set of distinct \emph{candidate states}; one state can reach the target through routes of
several types. For concept \(k\), the score of route \(e\) is \(a_{e,k}=f^E_k(h_u)+b^E_{r,k}+\log(1+w_e)\),
with a neural scorer \(f^E_k\) and a learned relation-type bias \(b^E_{r,k}\). The scorer sees the
candidate state, not the target state; the choice depends on the target through its candidate states,
relation types, and edge weights. Concept \(k\) draws on one \emph{latent route} \(E_{i,k}\in\mathcal R(i)\); the \emph{variational source posterior}
\(q_\phi(E_{i,k}=e\mid X_i)\) gives the \emph{route probability} that this route is \(e\). The \emph{source probability} of a state sums the probabilities of its routes:
\begin{equation}
  \begin{aligned}
  q_\phi(E_{i,k}=e\mid X_i)&=\frac{\exp(a_{e,k}/\tau_E)}{\sum_{e'\in\mathcal R(i)}\exp(a_{e',k}/\tau_E)},\\
  \alpha_{u\to i,k}&=\textstyle\sum_{e\in\mathcal R(i):\,\mathrm{src}(e)=u}q_\phi(E_{i,k}=e\mid X_i),
  \end{aligned}
  \label{eq:source-posterior}
\end{equation}
with temperature \(\tau_E>0\).

Each source state \(u\) defines a Gaussian component with location \(m_{u,k}=f^m_k(h_u)\) and scale
\(s_{u,k}=\softplus(f^s_k(h_u))+10^{-3}\), computed by small location and scale networks \(f^m_k,f^s_k\); routes from the
same state share it. The concept therefore has the mixture posterior
\begin{equation}
  q_\phi(C_{i,k}\mid X_i)=\sum_{u\in\mathcal S(i)}\alpha_{u\to i,k}\,
  \mathcal N(C_{i,k};m_{u,k},s_{u,k}^2),
  \label{eq:concept-mixture}
\end{equation}
with mean and variance
\begin{equation}
  \begin{aligned}
  \mu^C_{i,k}&=\textstyle\sum_{u}\alpha_{u\to i,k}m_{u,k},\\
  (\sigma^C_{i,k})^2&=\textstyle\sum_{u}\alpha_{u\to i,k}(s_{u,k}^2+m_{u,k}^2)-(\mu^C_{i,k})^2 .
  \end{aligned}
  \label{eq:concept-mean}
\end{equation}
\(\sigma^C_{i,k}\) thus combines within-source scale and uncertainty about which source was chosen.

\subsection{Additive Distributional Head}
\label{sec:additive_head}
The likelihood has \(P\) parameters, indexed by \(p\) (\(P=3\) for ZINB: mean, size, and
zero-inflation probability; \(P=2\) for NB and Gaussian; \(P=3\) for Student-\(t\)). With concept vector \(C_i=(C_{i,k})_{k=1}^K\), the head computes one link-scale
predictor per parameter,
\begin{equation}
  \eta_{i,p}=b_p+\sum_{k=1}^{K}g_{k,p}(C_{i,k})
  +\mathbf 1\{p=1\}\big[r_\psi(x_i^{\mathrm{lag}})+\rho_{\mathrm{pers}}\,x_i^{\mathrm{last}}\big],
  \label{eq:additive-head}
\end{equation}
where \(b_p\) is a learned intercept and the \emph{shape function} \(g_{k,p}:\mathbb R\to\mathbb R\) is
output \(p\) of a small single-input \emph{effect network} \(g_k\) of concept \(k\). The \emph{learned lag
correction} \(r_\psi\) is a small network with parameters \(\psi\) that maps up to four summaries
\(x_i^{\mathrm{lag}}\) of the target node's recent values to one number. The \emph{gated persistence
term} adds the node's latest value \(x_i^{\mathrm{last}}\), scaled by a learned gate
\(\rho_{\mathrm{pers}}=\sigma(\gamma_{\mathrm{pers}})\in(0,1)\). Both inputs are on the scale of the
target. Both terms are optional (\supp{S3}) and, through the indicator \(\mathbf 1\{p=1\}\), enter
only the first (mean or location) predictor \(\eta_{i,1}\). We name each predictor by its parameter (e.g., mean predictor, zero-inflation logit).

Inverse link functions \(\ell_p\) map \(\eta_{i,p}\) to valid parameters
\(\vartheta_{i,p}=\ell_p(\eta_{i,p})\): softplus gives the mean \(\mu_i\) and the size (inverse
dispersion) \(\kappa_i\), and a logistic sigmoid gives the zero-inflation probability \(\pi_i\). For
ZINB, \(\pi_i\) is the probability of a structural zero, not the total probability of zero:
the NB component can also generate zeros. The overall mean is \(\mu_i\), so the NB component has mean \(\mu_i/(1-\pi_i)\) (\supp{S3}).
Gaussian and Student-\(t\) likelihoods have location, softplus scale, and, for Student-\(t\), degrees of freedom
\(\nu_i=\min\{200,2.05+\softplus(\eta_{i,3})\}\). For given network weights \(\omega\) (\Cref{sec:training_objective}) and concept values, the parameters
\(\vartheta_i\) define the \emph{conditional distribution} \(p_\omega(y_i\mid C_i,X_i)\) of the target.

\subsection{Training and Prediction}
\label{sec:training_objective}
The objective combines the expected negative log-likelihood of the observed targets with
Kullback--Leibler (KL) terms that keep weights, latent routes, and concepts close to their priors.
The linear layers of the encoder, the source scorer, the location and scale networks \(f^m_k,f^s_k\), and the effect
networks have mean-field Gaussian \emph{variational weights} \(\omega\sim q_\theta(\omega)\) with a
zero-mean Gaussian prior \(p(\omega)\); \(\theta\) collects their means and scales. The source and concept
posteriors \(q_\phi\) are amortized: \(\phi\) denotes the weights of the scorer and the location and scale networks, a
part of \(\omega\). Conditional on \(\omega\), the variational family factorizes over concepts into
\(q_\phi(E_{i,k}\mid X_i)\,q_\phi(C_{i,k}\mid E_{i,k},X_i)\). The source prior \(p_i(E_{i,k})\) over
routes is uniform or \(p_i(E_{i,k}=e)\propto w_e\), and the concept prior \(p(C)\) is a zero-mean Gaussian (prior
scales and loss weights in \supp{S3}). With KL weights \(\lambda_\omega,\lambda_E,\lambda_C\ge0\) and \(N\) training targets, we minimize
\begin{align}
  \mathcal{L}
  &=\frac{1}{N}\sum_{i=1}^{N}\E_{q}\big[-\log p_\omega(y_i\mid C_i,X_i)\big]
  +\lambda_\omega\KL\big(q_\theta(\omega)\,\Vert\,p(\omega)\big)\nonumber\\
  &\quad+\frac{1}{NK}\sum_{i,k}\E_{q_\theta}\Big[\lambda_E\KL\big(q(E_{i,k})\,\Vert\,p_i(E_{i,k})\big)\nonumber\\
  &\qquad+\lambda_C\E_{q(E_{i,k})}\KL\big(q(C_{i,k}\mid E_{i,k})\,\Vert\,p(C_{i,k})\big)\Big],
  \label{eq:training-objective}
\end{align}
where \(\E_q\) averages over weights, latent routes, and concepts drawn from the variational posterior and
\(q(\cdot)\) abbreviates \(q_\phi(\cdot\mid X_i)\).
With \(\lambda_\omega=1/N\) and
\(\lambda_E=\lambda_C=K\) the objective is the normalized negative evidence lower bound (ELBO); the
reported configurations use other KL weights (a \(\beta\)-ELBO), some with an added
squared-error term on the target or on \(\log(1+y)\). Gumbel--max samples of the latent routes use
a straight-through softmax gradient \cite{jang2017gumbelsoftmax,maddison2017concrete}; concepts and
weights are reparameterized.

The \emph{posterior predictive distribution} averages the conditional distribution over the joint variational posterior of
latent routes, concepts, and weights; posterior-predictive scores and the two uncertainty terms of the report
use it. The \emph{posterior-mean forward pass} evaluates the model at the posterior-mean weights and the
concept means \(\mu^C_{i,k}\) and produces the point forecasts and the other report entries. Reported effects are therefore evaluated at
the concept means and generally differ from posterior-expected effects.

\section{The Local Report}
\label{sec:interpretability_uncertainty}

\paragraph{Report contents.}
For target \(i\), the \emph{complete local report} lists every term that enters the forecast, the resulting parameters, and the two uncertainty terms, for all
candidate states \(u\), concepts \(k\), and parameters \(p\) (defined below in \Cref{eq:effect-anchor} and after \Cref{prop:uncertainty_decomposition}):
\begin{equation}
  \begin{aligned}
  \big\{&\alpha_{u\to i,k},\ \mu^C_{i,k},\ \sigma^C_{i,k},\ D_{i,k,p},\ \widetilde b_p,\
  r_\psi(x_i^{\mathrm{lag}}),\\
  &\rho_{\mathrm{pers}}x_i^{\mathrm{last}},\ \vartheta_{i,p},\
  U_i^{\mathrm{alea}},\ U_i^{\mathrm{post}}\big\}.
  \end{aligned}
  \label{eq:local-explanation}
\end{equation}
Its entries answer Q1--Q3 within the model's computation: the conditional parameters \(\vartheta_{i,p}\)
and the split of posterior predictive uncertainty into \(U_i^{\mathrm{alea}}\) and
\(U_i^{\mathrm{post}}\) answer \textbf{Q1} (\Cref{prop:uncertainty_decomposition}); the source probabilities
\(\alpha_{u\to i,k}\) of encoded states and their group sums answer \textbf{Q2} (\Cref{prop:source_evidence_aggregation});
and the zero-anchored effects \(D_{i,k,p}\) of the concepts, their signed link-scale contributions, answer
\textbf{Q3} (\Cref{prop:additive_decomposition}). A compact report shows the leading concepts by \(|D_{i,k,p}|\)
for the parameter of interest (\Cref{fig:real-local-report}, \Cref{app:examples}).

\paragraph{Exact decomposition and source aggregation.}
\label{sec:architectural_properties}
A constant can be moved between \(g_{k,p}\) and \(b_p\) without changing \(\eta_{i,p}\), so shape functions are
defined only up to a constant. We therefore report \emph{zero-anchored effects}, which measure each
concept's term relative to the concept value \(C=0\), and move the constants into the \emph{anchored intercept}:
\begin{equation}
  \begin{aligned}
  D_{i,k,p}&=\widetilde g_{k,p}(C_{i,k})=g_{k,p}(C_{i,k})-g_{k,p}(0),\\
  \widetilde b_p&=b_p+\textstyle\sum_{k}g_{k,p}(0).
  \end{aligned}
  \label{eq:effect-anchor}
\end{equation}
This leaves \Cref{eq:additive-head} unchanged. The anchor \(C=0\) is the mean of the Gaussian concept
prior, a convention, not a validated reference value; signs of \(D_{i,k,p}\) are relative to it.
The identities below, proved in \supp{S2}, define what is exact in the report.

\begin{proposition}[Link-scale decomposition]
\label{prop:additive_decomposition}
For fixed input, weights, and concept values,
\(\eta_{i,p}=\widetilde b_p+\sum_{k}D_{i,k,p}+\mathbf 1\{p=1\}[r_\psi(x_i^{\mathrm{lag}})+\rho_{\mathrm{pers}}x_i^{\mathrm{last}}]\).
Removing the effects \(D_{i,k,p}\) of a concept subset \(\mathcal A\) subtracts exactly
\(\sum_{k\in\mathcal A}D_{i,k,p}\) from \(\eta_{i,p}\).
\end{proposition}

\noindent
In the report, \Cref{prop:additive_decomposition} applies to the posterior-mean forward pass. Because
the inverse links are nonlinear, effects on the parameter scale are not additive, and the moments of the
conditional and posterior predictive distributions are not decomposed.

\begin{proposition}[Source aggregation]
\label{prop:source_evidence_aggregation}
For any group \(\mathcal B\subseteq\mathcal R(i)\) of routes, such as all routes of one relation type,
\(\sum_{e\in\mathcal B}q_\phi(E_{i,k}=e\mid X_i)=q_\phi(E_{i,k}\in\mathcal B\mid X_i)\). For any group
\(\mathcal U\subseteq\mathcal S(i)\) of states, such as all states at one lag or in one region,
\(\sum_{u\in\mathcal U}\alpha_{u\to i,k}=q_\phi(\mathrm{src}(E_{i,k})\in\mathcal U\mid X_i)\).
\end{proposition}

\noindent
Shares of relation types therefore require route probabilities: a state reached through routes of
several types cannot be split by type once its routes are summed into \(\alpha_{u\to i,k}\). Unlike generic attention weights, source probabilities
are the mixture weights of the concept's distribution and can be scored against planted sources (\Cref{sec:stability});
\Cref{sec:fidelity} tests whether they matter for the forecast.

\begin{proposition}[Uncertainty decomposition]
\label{prop:uncertainty_decomposition}
Let the latent routes \(E_i=(E_{i,1},\ldots,E_{i,K})\), concepts \(C_i\), and weights \(\omega\) form
\(Z_i=(E_i,C_i,\omega)\), and let \(Y_i\) follow the posterior predictive \(\E_q[p(\cdot\mid Z_i,X_i)]\). With finite second moments,
\(\Var(Y_i\mid X_i)=\E_q[\Var(Y_i\mid Z_i,X_i)]+\Var_q(\E[Y_i\mid Z_i,X_i])\).
\end{proposition}

\noindent
We call the first term \emph{aleatoric} uncertainty, \(U_i^{\mathrm{alea}}\): the noise that the
conditional distribution retains even when latent routes, concepts, and weights are known; for NB it is
\(\E_q[\mu_i+\mu_i^2/\kappa_i]\) (ZINB: \supp{S3}). We call the second \emph{posterior-induced} uncertainty, \(U_i^{\mathrm{post}}\): the variance of the conditional mean
when latent routes, concepts, and weights vary under the joint variational posterior; unlike the decomposition of
Depeweg et al.~\cite{depeweg2018decomposition}, it includes latent-variable uncertainty. Two one-at-a-time
diagnostics probe \(U_i^{\mathrm{post}}\): latent-variable uncertainty resamples latent routes and concepts at
posterior-mean weights, and weight uncertainty resamples weights and recomputes the concept means
\(\mu^C_{i,k}\) under each draw. Because latent variables and weights interact, these diagnostics need not add
up to \(U_i^{\mathrm{post}}\) and can exceed it.

\paragraph{Reading the report.}
Q2 is answered for encoded states, which the encoder has already mixed with their neighborhoods, and
Q3 for concepts rather than individual raw observations. The target's own recent values enter through the lag correction and
persistence term, which can dominate the mean predictor (\Cref{fig:real-local-report}d); a high source probability
on the target's own earlier states is a different signal and may act on other predictors, as for concept 11 in \Cref{fig:real-local-report}.
Concept indices have no fixed order (permuting concepts together with their shape functions leaves
every forecast unchanged), so comparing fits requires matching (\Cref{sec:stability}).

\section{Experimental Protocol}
\label{sec:experiments}

\begin{table*}[t]
\centering
\caption{\textbf{Benchmark results on eleven hourly dynamic-graph datasets} (mean over seeds 42--44, Berlin \model{} 42--43; small numbers: s.d.). Bold: best per dataset and metric. All models are scored on the same 128 test windows. \model{}: Full fits of \Cref{sec:method}; NLL/CRPS from 64 joint posterior-predictive draws, MAE/\(R^2\) from the posterior-mean forward pass. DeepAR, STZINB-GNN (STZINB), and NGBoost also learn predictive distributions. Point forecasters (grey in panel a; LGBM: LightGBM, XGB: XGBoost) are scored with Gaussian or NB2 (quadratic-variance NB) distributions centered on their forecasts (training-split scale or overdispersion; \supp{S3}), so these NLL/CRPS values compare means, not learned uncertainty. STZINB-GNN applies only to count data (--). HVFHV: high-volume for-hire vehicles (ride-hailing); OPSD: Open Power System Data.}
\label{tab:od-forecasting-full-results}
\scriptsize
\setlength{\tabcolsep}{2.4pt}
\renewcommand{\arraystretch}{0.92}
\begin{tabular}{@{}ll@{\hspace{5pt}}rrrr@{\hspace{7pt}}rrrrr@{}}
\toprule
 & & \multicolumn{4}{c}{Learned predictive distributions} & \multicolumn{5}{c}{Point forecasters} \\
\cmidrule(lr){3-6}\cmidrule(l){7-11}
Dataset & Metric & \model{} & DeepAR & STZINB & NGBoost & LGBM & XGB & PDFormer & STAEformer & AGCRN \\
\midrule
\multicolumn{11}{@{}l}{\textbf{(a) Distributional accuracy}} \\
\multicolumn{11}{@{}l}{\textit{Private e-scooter OD}} \\
\quad Berlin & NLL$\downarrow$ & \best{1.134}\sd{0.002} & 1.157\sd{0.014} & 1.142\sd{0.001} & 1.270\sd{0.002} & \refcell{2.358\sd{0.002}} & \refcell{2.358\sd{0.002}} & \refcell{2.353\sd{0.001}} & \refcell{2.351\sd{0.002}} & \refcell{2.357\sd{0.001}} \\
 & CRPS$\downarrow$ & \best{0.670}\sd{0.006} & 0.714\sd{0.024} & 0.684\sd{0.001} & 0.750\sd{0.003} & \refcell{1.235\sd{0.005}} & \refcell{1.234\sd{0.005}} & \refcell{1.221\sd{0.002}} & \refcell{1.216\sd{0.005}} & \refcell{1.232\sd{0.002}} \\
\quad Hamburg & NLL$\downarrow$ & \best{0.931}\sd{0.001} & 0.960\sd{0.002} & 0.944\sd{0.001} & 1.029\sd{0.000} & \refcell{1.855\sd{0.002}} & \refcell{1.852\sd{0.004}} & \refcell{1.840\sd{0.000}} & \refcell{1.839\sd{0.001}} & \refcell{1.844\sd{0.000}} \\
 & CRPS$\downarrow$ & \best{0.461}\sd{0.000} & 0.482\sd{0.002} & 0.472\sd{0.001} & 0.505\sd{0.000} & \refcell{0.793\sd{0.003}} & \refcell{0.789\sd{0.005}} & \refcell{0.772\sd{0.000}} & \refcell{0.770\sd{0.002}} & \refcell{0.777\sd{0.000}} \\
\multicolumn{11}{@{}l}{\textit{Public mobility OD}} \\
\quad Chicago Divvy & NLL$\downarrow$ & \best{0.663}\sd{0.002} & 0.668\sd{0.003} & 0.683\sd{0.001} & 0.776\sd{0.002} & \refcell{1.916\sd{0.009}} & \refcell{1.917\sd{0.003}} & \refcell{1.977\sd{0.025}} & \refcell{1.981\sd{0.050}} & \refcell{1.958\sd{0.003}} \\
 & CRPS$\downarrow$ & \best{0.358}\sd{0.003} & 0.371\sd{0.005} & 0.371\sd{0.002} & 0.415\sd{0.001} & \refcell{0.785\sd{0.016}} & \refcell{0.786\sd{0.005}} & \refcell{0.887\sd{0.041}} & \refcell{0.892\sd{0.080}} & \refcell{0.856\sd{0.004}} \\
\quad Jersey City Citi Bike & NLL$\downarrow$ & \best{1.301}\sd{0.004} & 1.304\sd{0.000} & 1.331\sd{0.001} & 1.513\sd{0.001} & \refcell{2.420\sd{0.000}} & \refcell{2.423\sd{0.001}} & \refcell{2.481\sd{0.010}} & \refcell{2.464\sd{0.005}} & \refcell{2.450\sd{0.004}} \\
 & CRPS$\downarrow$ & \best{0.769}\sd{0.006} & 0.792\sd{0.004} & 0.817\sd{0.005} & 0.912\sd{0.002} & \refcell{1.224\sd{0.001}} & \refcell{1.233\sd{0.004}} & \refcell{1.406\sd{0.030}} & \refcell{1.356\sd{0.016}} & \refcell{1.315\sd{0.013}} \\
\quad NYC Citi Bike & NLL$\downarrow$ & \best{2.177}\sd{0.006} & 2.187\sd{0.002} & 2.189\sd{0.001} & 2.723\sd{0.001} & \refcell{3.828\sd{0.001}} & \refcell{3.829\sd{0.000}} & \refcell{3.840\sd{0.005}} & \refcell{3.847\sd{0.010}} & \refcell{3.876\sd{0.002}} \\
 & CRPS$\downarrow$ & \best{2.188}\sd{0.018} & 2.516\sd{0.016} & 2.438\sd{0.014} & 2.771\sd{0.007} & \refcell{4.613\sd{0.010}} & \refcell{4.636\sd{0.006}} & \refcell{4.775\sd{0.066}} & \refcell{4.878\sd{0.138}} & \refcell{5.254\sd{0.028}} \\
\quad NYC Yellow Taxi & NLL$\downarrow$ & 1.557\sd{0.012} & \best{1.517}\sd{0.003} & 1.553\sd{0.004} & 2.414\sd{0.013} & \refcell{4.836\sd{0.000}} & \refcell{4.837\sd{0.000}} & \refcell{4.851\sd{0.004}} & \refcell{4.847\sd{0.001}} & \refcell{4.972\sd{0.000}} \\
 & CRPS$\downarrow$ & \best{3.086}\sd{0.036} & 3.820\sd{0.072} & 4.144\sd{0.028} & 4.075\sd{0.033} & \refcell{12.212\sd{0.012}} & \refcell{12.249\sd{0.001}} & \refcell{12.762\sd{0.142}} & \refcell{12.642\sd{0.045}} & \refcell{17.174\sd{0.010}} \\
\quad NYC HVFHV & NLL$\downarrow$ & 4.054\sd{0.011} & \best{4.020}\sd{0.007} & 4.032\sd{0.018} & 5.920\sd{0.045} & \refcell{5.664\sd{0.000}} & \refcell{5.664\sd{0.000}} & \refcell{5.677\sd{0.005}} & \refcell{5.679\sd{0.005}} & \refcell{5.916\sd{0.003}} \\
 & CRPS$\downarrow$ & \best{12.535}\sd{0.127} & 18.632\sd{0.214} & 19.154\sd{0.671} & 15.146\sd{0.114} & \refcell{27.729\sd{0.005}} & \refcell{27.731\sd{0.006}} & \refcell{28.939\sd{0.444}} & \refcell{29.093\sd{0.463}} & \refcell{48.031\sd{0.236}} \\
\quad Washington DC Bikeshare & NLL$\downarrow$ & \best{0.794}\sd{0.000} & 0.800\sd{0.001} & 0.820\sd{0.001} & 0.997\sd{0.013} & \refcell{2.308\sd{0.005}} & \refcell{2.305\sd{0.002}} & \refcell{2.307\sd{0.002}} & \refcell{2.322\sd{0.028}} & \refcell{2.317\sd{0.002}} \\
 & CRPS$\downarrow$ & \best{0.524}\sd{0.000} & 0.537\sd{0.003} & 0.548\sd{0.002} & 0.650\sd{0.012} & \refcell{1.166\sd{0.012}} & \refcell{1.159\sd{0.004}} & \refcell{1.163\sd{0.004}} & \refcell{1.200\sd{0.070}} & \refcell{1.188\sd{0.005}} \\
\multicolumn{11}{@{}l}{\textit{Public sensor and energy}} \\
\quad Beijing Air Quality & NLL$\downarrow$ & 3.746\sd{0.007} & 3.783\sd{0.022} & -- & \best{3.646}\sd{0.004} & \refcell{5.308\sd{0.000}} & \refcell{5.315\sd{0.001}} & \refcell{5.321\sd{0.001}} & \refcell{5.320\sd{0.003}} & \refcell{5.311\sd{0.002}} \\
 & CRPS$\downarrow$ & 7.229\sd{0.105} & 7.609\sd{0.217} & -- & \best{6.776}\sd{0.026} & \refcell{20.197\sd{0.025}} & \refcell{20.613\sd{0.063}} & \refcell{20.982\sd{0.049}} & \refcell{20.940\sd{0.163}} & \refcell{20.406\sd{0.099}} \\
\quad UCI Electricity & NLL$\downarrow$ & \best{5.550}\sd{0.020} & 6.088\sd{0.052} & -- & 6.149\sd{0.015} & \refcell{9.634\sd{0.000}} & \refcell{9.634\sd{0.000}} & \refcell{9.635\sd{0.002}} & \refcell{9.636\sd{0.001}} & \refcell{9.636\sd{0.001}} \\
 & CRPS$\downarrow$ & \best{91.686}\sd{0.736} & 300.611\sd{5.875} & -- & 194.257\sd{43.887} & \refcell{1430.073\sd{0.554}} & \refcell{1430.784\sd{0.247}} & \refcell{1437.477\sd{8.952}} & \refcell{1440.673\sd{3.999}} & \refcell{1438.463\sd{5.540}} \\
\quad OPSD Renewables & NLL$\downarrow$ & \best{4.805}\sd{0.028} & 5.958\sd{0.075} & -- & 6.170\sd{0.020} & \refcell{8.912\sd{0.000}} & \refcell{8.911\sd{0.000}} & \refcell{8.917\sd{0.002}} & \refcell{8.917\sd{0.002}} & \refcell{8.914\sd{0.001}} \\
 & CRPS$\downarrow$ & \best{80.621}\sd{1.150} & 178.126\sd{8.659} & -- & 135.200\sd{0.402} & \refcell{701.159\sd{0.201}} & \refcell{698.640\sd{0.594}} & \refcell{713.334\sd{4.888}} & \refcell{713.055\sd{3.758}} & \refcell{705.979\sd{1.885}} \\
\midrule
\multicolumn{11}{@{}l}{\textbf{(b) Point accuracy}} \\
\multicolumn{11}{@{}l}{\textit{Private e-scooter OD}} \\
\quad Berlin & MAE$\downarrow$ & 1.000\sd{0.005} & 1.047\sd{0.029} & 1.006\sd{0.004} & 1.086\sd{0.009} & 0.973\sd{0.008} & 0.973\sd{0.007} & 0.951\sd{0.006} & \best{0.941}\sd{0.013} & 0.966\sd{0.012} \\
 & $R^2\!\uparrow$ & 0.810\sd{0.005} & 0.750\sd{0.028} & 0.782\sd{0.003} & 0.781\sd{0.002} & 0.820\sd{0.003} & 0.821\sd{0.002} & 0.827\sd{0.001} & \best{0.830}\sd{0.003} & 0.822\sd{0.001} \\
\quad Hamburg & MAE$\downarrow$ & 0.697\sd{0.001} & 0.722\sd{0.003} & 0.723\sd{0.005} & 0.753\sd{0.002} & 0.708\sd{0.007} & 0.702\sd{0.013} & \best{0.676}\sd{0.001} & 0.680\sd{0.004} & 0.691\sd{0.008} \\
 & $R^2\!\uparrow$ & 0.682\sd{0.000} & 0.643\sd{0.004} & 0.659\sd{0.001} & 0.637\sd{0.001} & 0.694\sd{0.003} & 0.698\sd{0.006} & 0.717\sd{0.000} & \best{0.719}\sd{0.002} & 0.711\sd{0.000} \\
\multicolumn{11}{@{}l}{\textit{Public mobility OD}} \\
\quad Chicago Divvy & MAE$\downarrow$ & 0.544\sd{0.004} & 0.574\sd{0.007} & 0.565\sd{0.004} & 0.597\sd{0.000} & 0.494\sd{0.017} & \best{0.487}\sd{0.003} & 0.559\sd{0.055} & 0.569\sd{0.058} & 0.520\sd{0.004} \\
 & $R^2\!\uparrow$ & 0.739\sd{0.007} & 0.651\sd{0.009} & 0.670\sd{0.005} & 0.654\sd{0.007} & \best{0.801}\sd{0.015} & 0.800\sd{0.005} & 0.704\sd{0.039} & 0.699\sd{0.078} & 0.734\sd{0.004} \\
\quad Jersey City Citi Bike & MAE$\downarrow$ & 1.138\sd{0.009} & 1.175\sd{0.008} & 1.194\sd{0.008} & 1.304\sd{0.001} & 0.972\sd{0.004} & \best{0.971}\sd{0.006} & 1.169\sd{0.055} & 1.118\sd{0.013} & 1.118\sd{0.016} \\
 & $R^2\!\uparrow$ & 0.776\sd{0.005} & 0.721\sd{0.003} & 0.719\sd{0.004} & 0.703\sd{0.002} & \best{0.819}\sd{0.001} & 0.812\sd{0.003} & 0.683\sd{0.023} & 0.721\sd{0.012} & 0.752\sd{0.010} \\
\quad NYC Citi Bike & MAE$\downarrow$ & 3.124\sd{0.014} & 3.515\sd{0.034} & 3.419\sd{0.012} & 3.641\sd{0.007} & \best{2.486}\sd{0.011} & 2.494\sd{0.011} & 2.793\sd{0.114} & 2.913\sd{0.172} & 3.217\sd{0.094} \\
 & $R^2\!\uparrow$ & 0.899\sd{0.002} & 0.798\sd{0.001} & 0.820\sd{0.007} & 0.857\sd{0.003} & \best{0.944}\sd{0.001} & 0.942\sd{0.001} & 0.925\sd{0.008} & 0.912\sd{0.017} & 0.866\sd{0.004} \\
\quad NYC Yellow Taxi & MAE$\downarrow$ & 4.366\sd{0.026} & 5.227\sd{0.114} & 5.659\sd{0.006} & 4.939\sd{0.036} & \best{3.001}\sd{0.020} & 3.062\sd{0.014} & 3.949\sd{0.321} & 3.696\sd{0.106} & 6.327\sd{0.048} \\
 & $R^2\!\uparrow$ & 0.929\sd{0.000} & 0.823\sd{0.006} & 0.795\sd{0.003} & 0.900\sd{0.002} & \best{0.972}\sd{0.000} & 0.971\sd{0.000} & 0.949\sd{0.006} & 0.954\sd{0.002} & 0.748\sd{0.000} \\
\quad NYC HVFHV & MAE$\downarrow$ & 17.594\sd{0.215} & 24.858\sd{0.265} & 25.617\sd{0.801} & 18.685\sd{0.112} & 10.659\sd{0.005} & \best{10.457}\sd{0.013} & 15.226\sd{1.535} & 15.545\sd{1.760} & 33.592\sd{0.225} \\
 & $R^2\!\uparrow$ & 0.923\sd{0.001} & 0.659\sd{0.005} & 0.642\sd{0.017} & 0.914\sd{0.001} & \best{0.973}\sd{0.000} & \best{0.973}\sd{0.000} & 0.946\sd{0.010} & 0.942\sd{0.010} & 0.472\sd{0.006} \\
\quad Washington DC Bikeshare & MAE$\downarrow$ & 0.766\sd{0.002} & 0.795\sd{0.005} & 0.813\sd{0.006} & 0.888\sd{0.011} & 0.679\sd{0.013} & 0.681\sd{0.001} & \best{0.678}\sd{0.005} & 0.722\sd{0.083} & 0.720\sd{0.010} \\
 & $R^2\!\uparrow$ & 0.805\sd{0.005} & 0.770\sd{0.003} & 0.761\sd{0.003} & 0.710\sd{0.016} & 0.854\sd{0.006} & \best{0.857}\sd{0.002} & 0.855\sd{0.002} & 0.839\sd{0.032} & 0.844\sd{0.002} \\
\multicolumn{11}{@{}l}{\textit{Public sensor and energy}} \\
\quad Beijing Air Quality & MAE$\downarrow$ & 9.470\sd{0.105} & 10.349\sd{0.332} & -- & \best{9.213}\sd{0.051} & 9.686\sd{0.054} & 10.145\sd{0.055} & 11.331\sd{0.203} & 11.145\sd{0.212} & 10.142\sd{0.039} \\
 & $R^2\!\uparrow$ & 0.964\sd{0.001} & 0.954\sd{0.003} & -- & \best{0.967}\sd{0.001} & 0.959\sd{0.001} & 0.950\sd{0.001} & 0.942\sd{0.001} & 0.943\sd{0.004} & 0.954\sd{0.002} \\
\quad UCI Electricity & MAE$\downarrow$ & 111.971\sd{0.510} & 445.318\sd{9.843} & -- & 189.168\sd{2.924} & 82.963\sd{0.947} & \best{81.965}\sd{0.500} & 111.000\sd{12.203} & 124.931\sd{0.910} & 119.495\sd{8.325} \\
 & $R^2\!\uparrow$ & 0.983\sd{0.000} & 0.451\sd{0.054} & -- & 0.972\sd{0.002} & \best{0.992}\sd{0.001} & 0.991\sd{0.000} & 0.985\sd{0.008} & 0.982\sd{0.004} & 0.984\sd{0.005} \\
\quad OPSD Renewables & MAE$\downarrow$ & 102.276\sd{1.229} & 251.267\sd{14.765} & -- & 187.187\sd{0.354} & 101.394\sd{0.429} & \best{97.652}\sd{1.118} & 112.778\sd{1.876} & 117.302\sd{5.674} & 111.715\sd{4.316} \\
 & $R^2\!\uparrow$ & 0.991\sd{0.000} & 0.794\sd{0.027} & -- & 0.984\sd{0.000} & 0.990\sd{0.000} & \best{0.992}\sd{0.000} & 0.981\sd{0.004} & 0.981\sd{0.003} & 0.987\sd{0.001} \\
\bottomrule
\end{tabular}
\end{table*}

\paragraph{Datasets.}
Eleven hourly dynamic-graph datasets cover aggregate OD data from two private e-scooter systems (Berlin,
Hamburg), six public mobility OD datasets
\cite{divvySystemData,citibikeSystemData,capitalBikeshareSystemData,nycTlcTripRecordData}, and three
public sensor and energy datasets \cite{uciElectricityLoadDiagrams,uciBeijingAirQuality,opsdTimeSeriesData}.
All use chronological 70/15/15 train/validation/test splits of history windows. Targets, units, periods, graph sizes, and splits of all datasets are listed in \supp{S3}.

\paragraph{Fits.}
\label{sec:model-versions}
We call the per-dataset reference configuration of the model of \Cref{sec:method} \emph{Full}; it
uses variational network weights. \Cref{tab:od-forecasting-full-results} reports Full fits with seeds 42--44 (Berlin 42--43). The Full
fits of Washington DC Bikeshare (DC), NYC Yellow Taxi (NYC), and Beijing Air Quality (Beijing) are also the matched
reference of all controlled ablations and design controls (\Cref{tab:ablation-main,tab:design-controls}),
of the fidelity and stability diagnostics, and of the case study. \Cref{app:reproducibility} and \supp{S3} list each dataset's configuration, including
whether it uses the lag correction and persistence term. The comparator
\basemodel{}, from the same code base, replaces the latent route and concept variables by deterministic
attention pooling over the routes. It was configured separately and is used on the synthetic benchmark (\supp{S8}) and in an earlier
masking test (\supp{S5}); the ablation in \Cref{sec:design-controls} tests the same pooling in the matched Full configuration.

\paragraph{Configuration and model selection.}
Each fit keeps the checkpoint with the lowest validation NLL (early stopping). All variants of a controlled comparison inherit the configuration, split, seeds,
optimizer, early-stopping rule, and budget of their Full reference, without variant-specific tuning.

\paragraph{Baselines.}
We compare with LightGBM \cite{ke2017lightgbm}, XGBoost \cite{chen2016xgboost}, AGCRN
\cite{bai2020agcrn}, STAEformer \cite{liu2023staeformer}, PDFormer \cite{jiang2023pdformer}, DeepAR
\cite{salinas2020deepar}, STZINB-GNN \cite{zhuang2022stzinbgnn}, and NGBoost \cite{duan2020ngboost}.
Additional comparisons on DC and Beijing cover the pretrained Chronos-2 \cite{ansari2025chronos2} (\Cref{sec:accuracy}),
AGCRN as a replacement encoder, and three-member ensembles (\Cref{sec:design-controls}).

\paragraph{Scores and estimators.}
Point accuracy is measured by the mean absolute error (MAE) and the coefficient of determination
\(R^2\), distributional accuracy by NLL and CRPS, both strictly proper \cite{gneiting2007strictly}. Point forecasters are scored with Gaussian or NB2 (quadratic-variance negative binomial) distributions centered on their forecasts, with training-split
scale or overdispersion \cite{thielmann2024namlss}, so their NLL and CRPS compare means only. \model{} posterior-predictive scores are Monte Carlo estimates over joint draws of
latent routes, concepts, and weights; like all baselines, they use the same 128 evenly spaced test windows.
\Cref{tab:od-forecasting-full-results} and the DC and Beijing variants use 64 draws, the NYC variants and their Full reference 512. Diagnostics of the report, such as the fidelity test, score the conditional distribution of the
posterior-mean forward pass (\Cref{sec:training_objective}). We call these \emph{posterior-mean} scores.

\paragraph{Source-deletion protocol.}
\label{sec:deletion-protocol}
The fidelity test (\Cref{sec:fidelity}) uses the Full fits of DC, NYC, and Beijing (seeds 42--44), 24 test
windows from eight chronological blocks, and all target nodes (368, 260, 12). For each target,
candidate states are ranked by their source probability averaged over concepts, and the top 10\% (at least
one; realized shares in \supp{S5}) are deleted by removing all their routes for all concepts (\emph{top deletion}). Route probabilities are renormalized, while
encoded states, lag correction, and persistence term stay fixed. Sixteen control sets
delete the same number of other candidate states (\emph{control deletion}), matched on relation type and time where possible. Losses are
posterior-mean scores: conditional NLL (primary) and CRPS (1024 conditional draws), with 95\% percentile bootstrap intervals from
5000 resamples of the eight block means.

\paragraph{Synthetic ground-truth benchmark.}
\label{sec:synthetic}
A negative binomial generator on an \(8\times8\) grid plants sources, concepts, shape functions,
dispersion, and aleatoric scale (\supp{S8}). We score concept and effect recovery (correlation after
matching and sign alignment), \emph{planted-source mass lift} (probability mass assigned to planted sources minus the mass under uniform selection), coverage, and the response of
posterior-induced uncertainty to controlled distribution shifts.

\section{Results}
\label{sec:results}

We report accuracy and architectural trade-offs, read one forecast along Q1--Q3, and test source
fidelity, concept stability, and recovery of planted ground truth.

\subsection{Forecast Accuracy}
\label{sec:accuracy}
In the main benchmark (\Cref{tab:od-forecasting-full-results}), \model{} has the best CRPS among the
models that learn predictive distributions on 10 of 11 datasets and the best NLL on 8. The exceptions are Beijing, where NGBoost is better
in both scores, and the NLL on NYC Yellow Taxi and NYC HVFHV, where DeepAR and STZINB-GNN are both lower. Our
primary test, a two-sided sign test over datasets, supports the CRPS advantage (10/11, \(p=0.012\); nine
public datasets 8/9, \(p=0.039\)) but not the NLL advantage (8/11, \(p=0.227\); 6/9, \(p=0.508\)).
One-sided paired \(t\)-tests over seeds against the strongest other model that learns predictive distributions, per
dataset and metric, favor \model{} in 18 of 22 comparisons (15 at \(p<0.05\)). For point forecasts,
\model{} stays within 0.07 of the strongest point forecaster in \(R^2\) on all eleven datasets
and exceeds it on Beijing.

\paragraph{Pretrained forecaster.} We run Chronos-2 \cite{ansari2025chronos2} zero-shot on the same 128
test windows of DC and Beijing and score both models by the mean pinball loss over nine quantiles (Full
with 256 draws). The two models receive different inputs: Chronos-2 sees only the target series,
\model{} also the graph and covariates. With the same short context (4 time steps on DC, 12 on
Beijing), \model{} is better (0.286 vs.\ 0.432 on DC; 3.91 vs.\ 4.16 on Beijing). With a 512-step context,
Chronos-2 is better on DC (0.254 vs.\ 0.286); on Beijing, \model{} stays slightly ahead (3.91 vs.\ 3.97, not in
every seed).

\begin{figure*}[t]
  \centering
  \begin{minipage}[t]{0.315\textwidth}\vspace{0pt}\centering
    {\small\textsf{\textbf{(a)} Which past states? (concept 11)}}\\[3pt]
    \includegraphics[width=\linewidth]{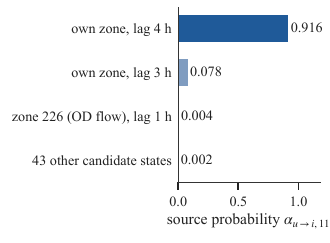}
  \end{minipage}\hfill
  \begin{minipage}[t]{0.315\textwidth}\vspace{0pt}\centering
    {\small\textsf{\textbf{(b)} Which parameters move? (concept 11)}}\\[3pt]
    \includegraphics[width=\linewidth]{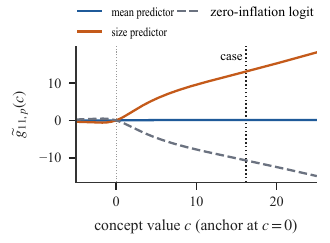}
  \end{minipage}\hfill
  \begin{minipage}[t]{0.315\textwidth}\vspace{0pt}\centering
    {\small\textsf{\textbf{(c)} Which distribution? (count scale)}}\\[3pt]
    \includegraphics[width=\linewidth]{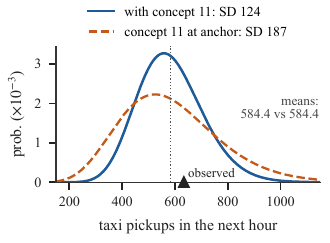}
  \end{minipage}\\[4pt]
  {\small\textsf{\textbf{(d)} Exact link-scale decomposition of this forecast}}\\[2pt]
  {\scriptsize\setlength{\tabcolsep}{4pt}
\begin{tabular}{@{}lrrrrrrr@{}}
\toprule
link & intercept & lag corr. & persistence & \textbf{concept 11} & other concepts & total $\eta_{i,p}$ & parameter \\
\midrule
mean & $0.63$ & $222.34$ & $359.88$ & $0.08$ & $1.51$ & $584.43$ & $\mu=584.4$ \\
size & $2.53$ & -- & -- & $13.08$ & $7.39$ & $22.99$ & $\kappa=23.0$ \\
zero-infl.\ logit & $-21.93$ & -- & -- & $-10.71$ & $-5.53$ & $-38.17$ & $\pi<10^{-16}$ \\
\bottomrule
\end{tabular}
}
  \caption{\textbf{Reading one forecast: NYC Yellow Taxi, one zone, forecast hour 2024-03-19 18:00--19:00}
  (Full fit, seed 42; posterior-mean forward pass; concepts numbered from 0). (a)~Source probabilities of concept 11 (46 candidate states
  reached through 47 routes). (b)~Its learned zero-anchored shape functions (stored effect network, fixed range); dotted line
  ``case'': this forecast's concept value (16.2). (c)~Conditional distribution at posterior-mean weights and
  concept means (not the scored posterior predictive), with concept 11's contribution and with concept 11 at
  its zero anchor, all other terms fixed; same mean (dotted line), lower spread (higher size means less
  dispersion). The observed count (634) is shown ex post. (d)~Link-scale terms of this
  forecast.}
  \Description{Three plots and a table. Left: horizontal bar chart of source probabilities of concept 11 over
  past states, dominated by the zone's own state at lag 4\,h. Middle: learned shape functions of concept 11 on the
  mean predictor, size predictor, and zero-inflation logit over concept values from -5 to 25. Right: two count distributions with
  the same mean; the one including concept 11 is narrower. Below: table of link-scale contributions of
  intercept, lag correction, persistence term, concept 11, and the other concepts.}
  \label{fig:real-local-report}
\end{figure*}

\subsection{Architectural Trade-Offs}
\label{sec:design-controls}
Each variant removes or replaces one component of the Full fit (\Cref{sec:model-versions}). \Cref{tab:ablation-main} averages the resulting changes over DC, NYC, and Beijing, and
\Cref{tab:design-controls} lists per-dataset scores of the variants that bear on the design. A
\emph{seed pair} compares a variant with the Full fit of the same seed.

\begin{table}[t]
\centering
\caption{\textbf{Controlled ablations} (seeds 42--44), relative to the matched Full reference (posterior-predictive scores as in \Cref{tab:design-controls}). $\Delta$N/C/M: relative NLL/CRPS/MAE change averaged over DC, NYC, and Beijing (\%; $+$ worse); $\Delta R^2$: change in percentage points ($+$ better). Source: synthetic planted-source mass lift; Concept/effect: synthetic concept/effect correlations (absolute values, higher is better; --: not run on the synthetic benchmark).}
\label{tab:ablation-main}
\tiny
\setlength{\tabcolsep}{1.5pt}
\resizebox{\columnwidth}{!}{%
\begin{tabular}{@{}lcccc@{}}
\toprule
Variant & $\Delta$N/C/M (\%) & $\Delta R^2$ (pp) & Source & Concept/effect \\
\midrule
Full & +0.0/+0.0/+0.0 & +0.00 & 0.344 & 0.706/0.622 \\
Deterministic attention pooling & +11.8/+19.4/+13.7 & $-$3.21 & 0.160$^{\dagger}$ & 0.805/0.777 \\
Uniform source pooling & +0.4/+4.2/+1.4 & $-$0.37 & 0.000 & 0.633/0.603 \\
$-$ relation gates & +1.3/+3.6/+3.4 & $-$0.98 & 0.305 & 0.705/0.663 \\
Generic MLP head & $-$0.4/$-$1.7/$-$1.9 & +0.54 & 0.425 & 0.734/--$^{\ddagger}$ \\
Deterministic weights & $-$0.9/$-$3.2/$-$2.5 & +0.59 & 0.316 & 0.709/0.614 \\
$-$ lag/persistence terms & +3.7/+24.7/+24.7 & $-$5.65 & -- & -- \\
$-$ source KL & +0.1/+1.3/+0.9 & $-$0.35 & 0.352 & 0.730/0.681 \\
$-$ concept KL & +0.8/+1.7/+1.1 & $-$0.40 & 0.366 & 0.747/0.641 \\
\bottomrule
\end{tabular}
}
\vspace{1pt}
\parbox{\columnwidth}{\tiny $^{\dagger}$Replaces the latent route and concept variables (model class of \basemodel{}): no categorical route, no Gaussian concept, no source or concept KL; the value is a deterministic source-weight proxy. $^{\ddagger}$The generic MLP head retains latent concepts but has no exact additive effect decomposition, so effect recovery is undefined.}
\end{table}

\begin{table}[t]
\centering
\caption{\textbf{Design controls} (matched Full configuration and budget, mean over seeds 42--44; posterior-predictive scores, 64 draws on DC/Beijing and 512 on NYC, 128 test windows). Lower is better; bold: best per column. Only the named component changes. Routed-vector controls and the AGCRN encoder were run on DC and Beijing only.}
\label{tab:design-controls}
\scriptsize
\setlength{\tabcolsep}{2.2pt}
\begin{tabular}{@{}lrrrrrr@{}}
\toprule
 & \multicolumn{2}{c}{DC} & \multicolumn{2}{c}{NYC} & \multicolumn{2}{c}{Beijing} \\
\cmidrule(lr){2-3}\cmidrule(lr){4-5}\cmidrule(l){6-7}
Variant & NLL & CRPS & NLL & CRPS & NLL & CRPS \\
\midrule
Full (\Cref{sec:method}) & 0.794 & 0.524 & 1.555 & 3.087 & 3.746 & 7.229 \\
Deterministic weights & \best{0.791} & \best{0.511} & \best{1.521} & \best{2.883} & 3.740 & 7.192 \\
Generic MLP head & 0.793 & 0.518 & 1.534 & 2.940 & 3.751 & 7.292 \\
Uniform source pooling & 0.797 & 0.532 & 1.565 & 3.411 & 3.753 & 7.262 \\
\midrule
Routed vectors, additive head & 0.800 & 0.535 & -- & -- & \best{3.710} & \best{7.027} \\
Routed vectors, generic MLP head & 0.813 & 0.558 & -- & -- & 3.784 & 7.433 \\
AGCRN encoder, same bottleneck and head & 0.858 & 0.593 & -- & -- & 3.934 & 7.754 \\
\bottomrule
\end{tabular}
\end{table}

\paragraph{Value of model components.}
Averaged over the three datasets, the latent route and concept variables, the learned source choice, the relation gates, and the
lag correction and persistence term all improve the forecast. Replacing the latent route and concept variables by
deterministic attention pooling (the model class of \basemodel{}; \supp{S4}) raises NLL/CRPS by
11.8\%/19.4\%, and replacing the learned source choice by uniform source pooling raises them by 0.4\%/4.2\%. Full has lower
mean scores than uniform source pooling on all three datasets, though not in every seed pair (NYC NLL and
Beijing CRPS each reverse once). Removing the relation gates costs 1.3\%/3.6\%, and removing the lag
correction and persistence term costs the most point accuracy of these components (24.7\% higher MAE). Replacing the encoder by AGCRN while
keeping the source choice, concepts, and additive head is worse in all six seed pairs on DC and Beijing. This control is not
capacity-matched (the AGCRN encoder has more parameters) and does not compare explanations. Removing
either KL term changes average NLL by at most 0.8\%.

\paragraph{Accuracy trade-offs.}
With the same concepts, a generic multilayer perceptron (MLP) head scores better than the additive
head on DC and NYC and worse on Beijing. Unlike the additive head, it does not provide a separate
additive contribution for each concept. Deterministic weights score better on average than variational
weights on each of the three ablation datasets (3/3 seed
pairs on DC and NYC; 3/3 NLL and 2/3 CRPS pairs on Beijing). On DC, they also win all nine combinations
of three seeds and three training-set fractions (25, 50, 100\%; 384 draws; \supp{S4}) in NLL, CRPS,
and the 90\% interval score, which penalizes both width and misses. The same ordering holds for
equal-weight three-member ensembles on DC and Beijing; ensembles of a plain AGCRN with a learned likelihood
are worse but differ in capacity and inputs (\supp{S7}). Deterministic weights keep the report but lose the weight part
of the posterior-induced uncertainty and the weight-uncertainty diagnostic. For withholding the least certain forecasts (selective prediction), this diagnostic ranked targets no better than the
predicted mean level (\supp{S4}).

\paragraph{Scalar concepts versus routed vectors.}
Whether the scalar concept costs accuracy depends on the dataset. The closest alternative keeps the source choice
and additivity but feeds each concept's routed vector, instead of a scalar, into the additive head; it
still yields one signed effect per concept. With additive heads on both, scalar concepts score better on
DC (CRPS 2.1\% lower) and routed vectors on Beijing (2.8\% lower), each in 3/3 seed pairs. When both use a
generic MLP head, scalar concepts lower CRPS relative to routed vectors by 7.3\% (DC) and 1.9\% (Beijing).
These comparisons change the scalar concept together with its Gaussian mixture and concept KL term, not only
the dimension.

\paragraph{Concept count.} \(K\) is a capacity hyperparameter, and scores change little over a
fourfold range. In three-seed sweeps, \(K=10\), 20, and 40 give NLL 0.800/0.794/0.797 and CRPS
0.540/0.524/0.525 on DC, and \(K=8\), 16, and 32 give NLL 3.739/3.746/3.744 and CRPS 7.180/7.229/7.162
on Beijing (\supp{S6}).

\subsection{Reading One Forecast}
\label{sec:case-study}
\Cref{fig:real-local-report} reads one NYC Yellow Taxi forecast of the Full fit (seed 42) along the three
questions. The mean predictor is dominated by the lag correction (222.3) and the persistence term (359.9;
panel d), so the concepts act mainly on the other two predictors. Concept 11
has the largest contribution to the size predictor of the twelve concepts (\Cref{app:examples}). For Q2, it draws
almost entirely on the zone's own encoded states at lag 4\,h (0.916) and lag 3\,h
(0.078; panel a). For Q3, its learned shape functions (panel b) raise the size predictor and lower the
zero-inflation logit with growing concept value while leaving the mean predictor almost unchanged; at this
forecast, its zero-anchored effects are \(+0.08\) (mean), \(+13.08\) (size), and \(-10.71\)
(zero-inflation logit). For Q1, with all other terms fixed, the concept moves the expected count only
from 584.35 to 584.43 but raises the NB size from 9.9 to 23.0 (panel c). The conditional standard
deviation thus falls from 187 to 124, and the conditional 90\% interval narrows from [314, 922] to
[396, 802]; the change in the zero-inflation probability (\(10^{-12}\) to \(10^{-17}\)) is negligible.
This compares terms within one fit, not retrained models; the other seeds use different concepts and
source allocations (\supp{S10}).

\subsection{Source Fidelity}
\label{sec:fidelity}
Do high-probability sources matter for the forecast? If they do, deleting the sources that the report
ranks highest should hurt the forecast more than deleting matched control states. We test this with the
source-deletion protocol of \Cref{sec:deletion-protocol} on the posterior-mean forward pass that produces the
report. The contrast is the loss after top deletion minus the loss after control deletion, so positive
values mean that top deletion hurts more (tables in \supp{S5}).

Top deletion degrades CRPS more than control deletion on all three datasets:
\(+0.012\) [0.004, 0.022] on DC, \(+0.049\) [0.014, 0.092] on NYC, and \(+0.031\) [0.002, 0.064] on
Beijing. For the primary NLL, only the DC interval excludes zero (\(+0.017\) [0.001, 0.043]; NYC \(+0.002\)
[\(-0.005\), 0.008]; Beijing \(+0.006\) [\(-0.003\), 0.015]).

\paragraph{Further diagnostics.}
A window-level masking test from an earlier version of this study and a test that replaces the raw values
of top-source nodes are reported in \supp{S5}.

\subsection{Concept Stability and Recovery}
\label{sec:stability}
\paragraph{Seed stability.} We match concepts between Full fits of different seeds by absolute correlation and sign on 48 validation
windows. On test data, matched concept values correlate at 0.72, 0.62, and 0.87 on DC, NYC, and Beijing,
against 0.46, 0.44, and 0.85 for random assignments. On Beijing, all 48 concepts of the three fits
associate most strongly with the same proxy descriptor, the neighbor-history mean (\supp{S6}), so a shared
signal dominates. Individual signed effects agree much less (0.40, 0.48, and 0.04, averaged over
concepts, fit pairs, and likelihood parameters). Summed concept contributions, excluding intercept, lag correction, and
persistence term, correlate at 0.88 or more except for zero inflation on DC and NYC (mean/size/zero inflation: DC
0.990/0.980/0.196, NYC 0.883/0.960/0.663; location/scale/degrees of freedom: Beijing 0.998/0.997/0.984;
\supp{S6}).

\paragraph{Synthetic recovery.} On the synthetic benchmark, the Full configuration recovers sources better
than the comparators with deterministic attention, but concepts and effects less well. Its planted-source
mass lift is 0.344, against 0.160 for the source weights of the matched deterministic-attention-pooling variant
(a proxy; \Cref{tab:ablation-main}) and 0.285 for the separately configured \basemodel{} (\supp{S8}). Its
concept and effect correlations are 0.706/0.622, against 0.805/0.777 and 0.816/0.790. Removing either KL
term improves source, concept, and effect recovery together, so source recovery and concept and effect
recovery are not in general traded off. In 18 further fits under three
levels of source redundancy (\supp{S8}), mean matched-concept correlations of Full range from 0.52 to
0.83 and correlations of effects on the mean predictor from \(-0.17\) to 0.85, and one planted effect changes sign across
seeds. These results distinguish the recovery of source allocations from the recovery of individual
latent concepts and their effects.

\section{Discussion}
\label{sec:discussion}

\paragraph{Division of roles in the report.}
Beyond the sources a concept drew on, the report shows which parameter it moved. In all three NYC fits of the case in \Cref{fig:real-local-report}, the lag correction and persistence term dominate
the mean predictor, and the concepts make up most of the size predictor (\supp{S11}). For this forecast, the fitted model thus divides the work: the zone's own
recent values largely determine the expected count, and the concepts set how widely the count may vary around it.
Which concepts take this role differs between seeds; the division itself does not.

\paragraph{Choosing a model variant.}
\model{} supports both deterministic and variational network weights. Deterministic weights achieved better
predictive scores on DC, NYC, and Beijing while retaining source attribution, additive concept effects,
and latent-variable uncertainty. Variational weights, used in the Full fits for the main benchmark and
diagnostics, additionally allow us to quantify weight uncertainty (\Cref{sec:design-controls}).

\paragraph{Interpretation of local reports.}
The learned concepts describe the computation of an individual fitted model rather than predefined
semantic categories. Their signed contributions are measured relative to the zero anchor and are not
causal effects. Across fits, summed contributions are generally more stable than individual concept
effects. The decomposition is exact on the link scale in the posterior-mean forward pass, not on the
scale of the conditional or posterior predictive distribution.

Our source-deletion experiments evaluate the posterior-mean report rather than the posterior predictive distribution.

\section{Conclusion}

We introduced \model{}, a probabilistic dynamic-graph forecaster that connects source attribution
with additive distributional regression through scalar latent concepts. Its local reports trace each
concept from encoded historical states to signed contributions to individual distribution parameters,
yielding an exact link-scale decomposition of the posterior-mean forward pass.

Among the evaluated models that learn predictive distributions, \model{} achieves the best CRPS
on ten of eleven datasets. Controlled source-deletion experiments further show that removing
highly ranked encoded states degrades the conditional CRPS more than removing matched controls on
all three datasets tested.

These results demonstrate that competitive probabilistic forecasting on dynamic graphs can be
combined with an intrinsically interpretable account of how historical information enters the
forecast and how concepts shape its distributional parameters.

\paragraph{Ethical Considerations and Generative AI Usage.}

The study uses aggregate data under applicable terms without direct identifiers or interaction with human
participants. Any deployment would require separate review of licensing, privacy, fairness, and human
oversight. OpenAI ChatGPT assisted with language editing and drafting; the authors reviewed the resulting text and remain responsible for all claims.

\bibliography{references}

\appendix
\setcounter{table}{0}
\renewcommand{\thetable}{A.\arabic{table}}
\section{Reproducibility Essentials}
\label{app:reproducibility}

\begin{table}[h]
\centering
\caption{Configuration of the Full fits (stored run arguments; seeds 42--44). Width: hidden width of the encoder; GNN layers: \(L\);
\(+\)log1p-MSE, \(+\)MSE: added mean-squared error on \(\log(1+y)\) or \(y\) (\supp{S3}). Windows:
train/validation/test history windows. Epochs: maximum. Draws: 512 for the NYC variants and their Full reference.}
\label{tab:configs}
\scriptsize
\setlength{\tabcolsep}{2.5pt}
\begin{tabular}{@{}lccc@{}}
\toprule
 & DC & NYC & Beijing \\
\midrule
Likelihood & ZINB & ZINB & Student-\(t\) \\
Concepts \(K\) / width / GNN layers & 20 / 128 / 3 & 12 / 96 / 3 & 16 / 64 / 2 \\
History \(T\) / lag summaries & 4 / 4 & 4 / 4 & 12 / 4 \\
Effect network (width\(\times\)layers) & 64\(\times\)2 & 32\(\times\)2 & 16\(\times\)2 \\
Temperature \(\tau_E\) / source prior & 0.20 / \(\propto w_e\) & 0.70 / uniform & 0.92 / uniform \\
Objective & \(\beta\)-ELBO & \(+\)log1p-MSE & \(+\)MSE \\
Learning rate / schedule & \(7.0\cdot10^{-4}\) / cosine & \(2.2\cdot10^{-3}\) / cosine & \(2.6\cdot10^{-3}\) / plateau \\
Epochs / patience (val.\ NLL) & 500 / 100 & 500 / 100 & 500 / 100 \\
Windows & 1526/327/327 & 1526/327/327 & 24536/5257/5259 \\
Scored test windows / draws & 128 / 64 & 128 / 64 & 128 / 64 \\
\bottomrule
\end{tabular}
\end{table}

\paragraph{Configuration provenance.}
DC and Chicago Divvy reuse a configuration transferred from other public OD datasets. \supp{S3} lists the
configuration of every dataset.

\paragraph{Candidates and estimators.}
The candidate states of a target are the source states of all its candidate routes (the target state itself, earlier states of the same node, and the latest states of other nodes connected by OD-flow or sensor edges). Draw counts:
posterior-predictive scores 64 (\Cref{tab:od-forecasting-full-results} and the DC and Beijing variants) or 512 (NYC variants and
their Full reference, rescored); fidelity-test conditional
CRPS 1024; ensembles 384; training-set-fraction comparison 384; Chronos-2 comparison 256.

\paragraph{Runtime and memory.}
On one RTX 4090 with the graph in memory, one forward pass of a Full fit takes 19.5 ms (DC) and 13.1 ms
(Beijing) per window, 64-draw posterior-predictive scoring 855 and 702 ms, and the uncertainty terms and one-at-a-time diagnostics of the report (64 draws for
each of three sampling passes) 2.3 and 1.9 s; peak allocated GPU memory of the forward pass is 74 and 37 MiB. Each value is the median of ten
repetitions (\supp{S3}).

\paragraph{Data and code.}
Code, exact configurations of the nine public datasets and the synthetic benchmark, and public-data
acquisition, preprocessing, and evaluation scripts are maintained in a private repository at
\url{https://github.com/julianteusch/RouteNAM}. The nine public datasets are built with this code, which
also contains the synthetic generator. The Berlin and Hamburg datasets are private aggregate e-scooter OD
data and cannot be shared.

\section{Worked Examples}
\label{app:examples}
\setcounter{figure}{0}
\renewcommand{\thefigure}{B.\arabic{figure}}

\begin{figure*}[t]
  \centering
  \includegraphics[width=\textwidth]{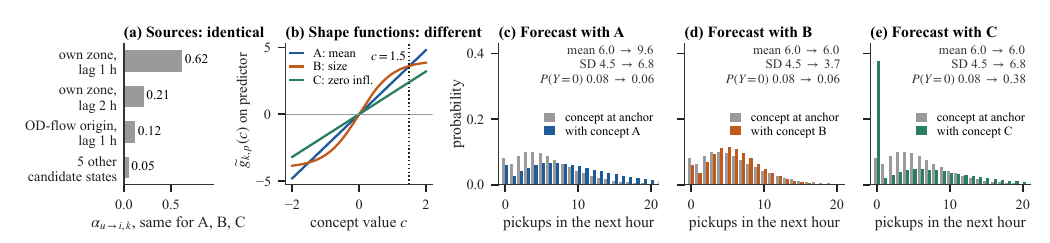}
  \caption{\textbf{Constructed example: identical source probabilities, different effects.} Three
  hypothetical concepts A, B, and C of one low-count OD zone have the same source probabilities (a) and the
  same value \(c=1.5\), but each zero-anchored shape function acts on a different predictor (b). Grey
  bars: forecast with the concept at its anchor \(c=0\) (overall mean 6, size 3, zero-inflation probability
  \(\pi=0.05\); with the zeros of the NB component, \(P(Y=0)=0.08\));
  colored bars: forecast with the concept's term added, all other terms fixed (c--e). The distributions
  are computed with the ZINB inverse links; no model was fitted.}
  \Description{Five panels. (a) Bar chart of four source probabilities shared by concepts A, B, and C.
  (b) Three shape functions over the concept value, one on the mean predictor, one on the size predictor, and one on
  the zero-inflation logit. (c) to (e) Count distributions with each concept at its anchor and with its term added: A shifts the
  distribution to higher counts, B narrows it around the same mean, and C adds a spike at zero.}
  \label{fig:toy-example}
\end{figure*}

\begin{figure*}[t]
  \centering
  \includegraphics[width=\textwidth]{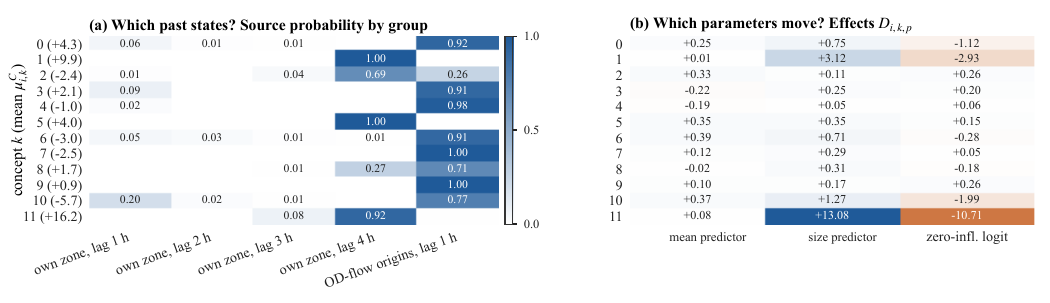}
  \caption{\textbf{All twelve concepts of the forecast in \Cref{fig:real-local-report}} (NYC Yellow
  Taxi, Full fit, seed 42; concepts numbered from 0; row labels give the concept mean \(\mu^C_{i,k}\)). (a)
  Source probabilities grouped into the zone's own states at lags 1--4\,h (\Cref{sec:problem}) and the
  other zones that reach the target through OD-flow edges; each group sum is the exact probability of an event of the latent
  route (\Cref{prop:source_evidence_aggregation}), so each row sums to one; blank cells are below 0.005. (b)
  Zero-anchored effects \(D_{i,k,p}\) on the three predictors. Both panels show the values saved for this case;
  \(\sigma^C_{i,k}\) and the uncertainty terms were not saved.}
  \Description{Two heat maps with one row per concept. Left: source probability in five groups; concepts
  1, 5, and 11 put nearly all probability on the zone's own state at lag 4\,h, most others on
  OD-flow origins. Right: effects on the mean predictor, size predictor, and zero-inflation logit; concept 11 has
  the largest values, +13.08 on the size predictor and -10.71 on the zero-inflation logit.}
  \label{fig:nyc-complete-report}
\end{figure*}

\paragraph{Why source probabilities are not enough.}
\Cref{fig:toy-example} isolates question Q3. The three concepts draw on the same past states with the
same probabilities and take the same value, so an explanation by source probabilities would be identical for
all three. Their shape functions differ. A acts on the mean predictor and raises the expected count from 6.0 to
9.6, which also widens the distribution (standard deviation, SD, 4.5 to 6.8). B acts on the size predictor and narrows the
distribution around an unchanged mean (SD 4.5 to 3.7). C acts on the zero-inflation logit and raises the
probability of no pickups from 0.08 to 0.38. Because the first parameter is the overall mean, the mean stays
unchanged and the NB component shifts upward to compensate (SD 4.5 to 6.8). Only the zero-anchored effects, part of every local
report, distinguish these forecasts. Concept 11 in \Cref{fig:real-local-report} follows the pattern of B: it raises the size predictor at
an almost unchanged mean, and its effect on the zero-inflation probability is negligible at this forecast.

\paragraph{All concepts of one forecast.}
\Cref{fig:nyc-complete-report} extends \Cref{fig:real-local-report} from one concept to all twelve.
Three concepts (1, 5, 11) place at least 0.9 of their source probability on the zone's own state at
lag 4\,h, concept 2 places 0.69 there, and the remaining eight draw at least 0.7 from OD-flow
origins in the latest time step. The four concepts
that draw mostly on the zone's own states (1, 2, 5, 11) contribute \(+16.66\) of the summed concept contributions
(\(+20.46\)) on the size predictor and \(-13.24\) of \(-16.24\) on the zero-inflation logit; the OD-flow concepts
contribute \(+3.80\) and \(-3.00\). No concept moves the mean predictor by more than 0.39, consistent with the
dominance of the lag correction and persistence term there (\Cref{fig:real-local-report}d). Concepts 1 and 5
repeat the point of \Cref{fig:toy-example} with fitted values: both place about 1.00 on the zone's own
state at lag 4\,h, but concept 1 moves the size predictor by \(+3.12\) and the zero-inflation logit by
\(-2.93\); concept 5 moves them only by \(+0.35\) and \(+0.15\). This reading
concerns one fit: concept indices and source allocations differ across seeds (\supp{S10}).

\paragraph{Reading a report in four steps.}
(1)~Start from the parameters of the conditional distribution, the posterior predictive uncertainty, and the parameter of
interest (Q1). (2)~Rank concepts by
\(|D_{i,k,p}|\) on that parameter's predictor and compare them with the anchored intercept, lag-correction, and persistence terms;
the terms add up exactly to \(\eta_{i,p}\) (\Cref{prop:additive_decomposition}; Q3). (3)~For the leading
concepts, read the source probabilities grouped by lag, or the route probabilities grouped by relation type, where useful (Q2). (4)~Locate the
concept value on its shape function; where the function is steep, a wide concept distribution
(\(\sigma^C_{i,k}\), if saved) makes the effect uncertain. \supp{S11} applies these steps to further cases
and adds global views.

\end{document}


\begin{abstract}
This supplement accompanies the paper. It lists notation (\ref{supp:notation}), proofs (\ref{supp:proofs}),
experimental and reproducibility details (\ref{supp:details}), complete controlled comparisons
(\ref{supp:controls}), the source-fidelity protocol and results (\ref{supp:fidelity}), concept stability and
concept-count sweeps (\ref{supp:stability}), further baselines (\ref{supp:baselines}), the synthetic
benchmark (\ref{supp:synthetic}), diagnostics of an earlier version of this study (\ref{supp:diagnostics}),
per-seed details of the NYC case (\ref{supp:nyc}), and worked examples with further visualizations of local
reports, global shape functions, source choices, uncertainty, and source deletion (\ref{supp:examples}). Section,
equation, table, and figure numbers without the prefix S refer to the paper.
\end{abstract}
\maketitle

\section{Notation}
\label{supp:notation}

\Cref{tab:notation} lists the symbols of the paper, grouped as they appear in Sections~3--5.

\begin{table*}[!htbp]
  \centering
  \caption{Notation used in the paper.}
  \label{tab:notation}
  \scriptsize
  \setlength{\tabcolsep}{3pt}
  \renewcommand{\arraystretch}{1.05}
  \begin{tabularx}{\textwidth}{@{}p{1.9in}X@{}}
    \toprule
    Symbols & Meaning \\
    \midrule
    \(t,\tau,T\) & time of the latest observed state (the forecast is for \(t+1\)), historical time inside the window, window length \\
    \(\mathcal G_t=(\mathcal V,\mathcal E_t)\), \(v\) & graph at time \(t\) with node set and edge set; a node \\
    \(x_{\tau,v},c_v,\xi_\tau,X_t,y_{t+1,v}\), \(\theta\) & node features, static covariates, global covariates, history window, label; learned (variational) parameters \\
    node-time state \((\tau,v)\); target \(i=(t,v)\), \(y_i\), \(X_i\); lag & a node at one time inside the window; the latest observed state of the forecast node, its label \(y_{t+1,v}\), its window \(X_t\); the lag of \((\tau,v)\) is \(t+1-\tau\) hours \\
    \(x_j\), \(h_j^{(l)}\), \(h_u=h_u^{(L)}\), \(L\), \(H\) & vertex features, hidden representation after \(l\) layer updates, encoded state, number of encoder layers, hidden width \\
    \(e=(j,i,r)\), \(r\), \(w_e\), \(d_i\) & edge from \(j\) to \(i\), its type and weight, weighted in-degree of \(i\) \\
    \(m_e\), \(\tilde m_i\), \(\bar m_i\), \(\zeta_i\) & message, message sum, weighted mean message, input of the layer update \\
    \(W_{\mathrm{in}},b_{\mathrm{in}},W_{\mathrm{msg}},W_{\mathrm{upd}},b_{\mathrm{upd}}\), \(\gamma_r\) & learned maps and biases, relation-gate parameters \\
    \(\sigma\), \(\operatorname{GELU}\), \(\odot\), \([\cdot]\) & logistic sigmoid, activation, elementwise product, concatenation \\
    \(\mathcal R(i)\), \(\mathcal S(i)\), \(\mathrm{src}(e)\) & incoming routes of target \(i\), distinct candidate states, source state of route \(e\) \\
    \(E_{i,k}\), \(E_i\), \(a_{e,k}\), \(f^E_k\), \(b^E_{r,k}\), \(\alpha_{u\to i,k}\), \(\tau_E\) & latent route of concept \(k\), vector over concepts, route score, scorer, relation-type bias, source probability (summed over routes), temperature \\
    \(C_{i,k}\), \(C_i\), \(f^m_k,f^s_k\), \(m_{u,k}\), \(s_{u,k}\), \(\mu^C_{i,k}\), \(\sigma^C_{i,k}\), \(K\) & scalar concept, vector over concepts, location and scale networks, component location/scale, concept posterior mean/standard deviation, number of concepts \\
    \(g_k\), \(g_{k,p}\), \(\widetilde g_{k,p}\), \(D_{i,k,p}\), \(b_p\), \(\widetilde b_p\) & effect network of concept \(k\), its shape function for parameter \(p\), zero-anchored shape function, zero-anchored effect, raw and anchored intercept \\
    \(r_\psi(x_i^{\mathrm{lag}})\), \(\psi\), \(\rho_{\mathrm{pers}}=\sigma(\gamma_{\mathrm{pers}})\), \(x_i^{\mathrm{last}}\) & learned lag correction and its parameters, persistence gate and its logit, latest observed value of the target node \\
    \(\eta_{i,p}\), \(\ell_p\), \(\vartheta_{i,p}\), \(P\) & link-scale predictor, inverse link function, distribution parameter, number of parameters \\
    \(\mu_i,\kappa_i,\pi_i,\nu_i\) & NB/ZINB overall mean, size (inverse dispersion), zero-inflation probability; Student-\(t\) degrees of freedom \\
    \(\omega\), \(q_\theta(\omega)\), \(p(\omega)\) & variational weights, their posterior (means and scales \(\theta\)), their prior \\
    \(q_\phi\), \(\phi\), \(p_i(E)\), \(p(C)\) & amortized posteriors of latent routes and concepts, weights of the scorer and the location and scale networks (part of \(\omega\)), source and concept priors \\
    \(\lambda_\omega,\lambda_E,\lambda_C\), \(N\), \(\mathcal L\) & KL weights, number of training targets, training objective \\
    \(Y_i\), \(Z_i\), \(U_i^{\mathrm{alea}}\), \(U_i^{\mathrm{post}}\) & random label under the posterior predictive, joint latent routes, concepts, and weights, aleatoric and posterior-induced uncertainty \\
    \(\mathcal A\), \(\mathcal B\), \(\mathcal U\) & concept subset, route group, state group \\
    \bottomrule
  \end{tabularx}
\end{table*}

\section{Proofs}
\label{supp:proofs}

\paragraph{Proposition 5.1 (Link-scale decomposition).}
Fix input, weights, and concept values. By \Cref{eq:effect-anchor-s},
\(b_p+\sum_k g_{k,p}(C_{i,k})=\widetilde b_p+\sum_k\widetilde g_{k,p}(C_{i,k})\), so substituting into the
additive head gives
\(\eta_{i,p}=\widetilde b_p+\sum_kD_{i,k,p}+\mathbf 1\{p=1\}[r_\psi(x_i^{\mathrm{lag}})+\rho_{\mathrm{pers}}x_i^{\mathrm{last}}]\).
Removing the effects \(D_{i,k,p}\) for \(k\in\mathcal A\) while holding everything else fixed subtracts
exactly \(\sum_{k\in\mathcal A}D_{i,k,p}\) from \(\eta_{i,p}\). The identity holds on the link scale only; after a
nonlinear inverse link the parameter changes are not additive.
\begin{equation}
  \widetilde g_{k,p}(c)=g_{k,p}(c)-g_{k,p}(0),\qquad \widetilde b_p=b_p+\textstyle\sum_kg_{k,p}(0).
  \label{eq:effect-anchor-s}
\end{equation}

\paragraph{Proposition 5.2 (Source aggregation).}
\(E_{i,k}\) is categorical on the route set \(\mathcal R(i)\). For \(\mathcal B\subseteq\mathcal R(i)\), the event
\(\{E_{i,k}\in\mathcal B\}\) is the disjoint union of \(\{E_{i,k}=e\}\), \(e\in\mathcal B\); finite additivity gives
\(q_\phi(E_{i,k}\in\mathcal B\mid X_i)=\sum_{e\in\mathcal B}q_\phi(E_{i,k}=e\mid X_i)\). A state group
\(\mathcal U\subseteq\mathcal S(i)\) corresponds to the route group \(\{e:\mathrm{src}(e)\in\mathcal U\}\), so
\(\sum_{u\in\mathcal U}\alpha_{u\to i,k}\) is the probability of that event. Because the Gaussian component of a
route depends only on its source state, the mixture over routes equals the mixture over states with the summed
weights \(\alpha_{u\to i,k}\). Normalization gives the empty-set, full-set, and partition identities.

\paragraph{Proposition 5.3 (Uncertainty decomposition).}
With \(m_i(z)=\E[Y_i\mid Z_i=z,X_i]\) and \(v_i(z)=\Var(Y_i\mid Z_i=z,X_i)\) and finite second moments, the laws
of total expectation and total variance give \(\E[Y_i\mid X_i]=\E_q[m_i(Z_i)]\) and
\(\Var(Y_i\mid X_i)=\E_q[v_i(Z_i)]+\Var_q(m_i(Z_i))\). The first term is the expected conditional variance
(aleatoric); the second is the variance of the conditional mean over latent routes, concepts, and weights (posterior-induced).

\section{Experimental and Reproducibility Details}
\label{supp:details}

\paragraph{Graph construction.}
All real datasets are hourly and time ordered. The private e-scooter and the public bike-share OD datasets
assign trips to 1-km grid cells by their start and end coordinates; the NYC taxi and ride-hailing datasets use
taxi zones, placed on the same 1-km grid; sensor, electricity, and renewable datasets use their native
station, client, or series nodes. Unless fixed by a dataset file, runs use chronological 70/15/15
train/validation/test splits of history windows. In the OD instantiation the node-time features are
\[
  \begin{aligned}
  x_{\tau,v}=[&\log(1+p_{\tau,v}),\log(1+q_{\tau,v}),\log(1+l_{\tau,v}),\\
  &\rho(v),\chi(v),a_\tau,o_{\tau,v},c_v,\xi_\tau],
  \end{aligned}
\]
with pickup, dropoff, and local-trip counts \(p,q,l\), spatial descriptors \(\rho,\chi\), calendar encodings
\(a_\tau\), OD summaries \(o_{\tau,v}\), static covariates \(c_v\), and global covariates \(\xi_\tau\) (symbols local
to this paragraph). OD graphs contain self-loops, directed OD-flow edges, and temporal same-node edges in both directions; sensor
graphs replace OD flow by edges to the 5 nearest stations (Beijing) or the 8 most correlated series (UCI, OPSD),
weighted as stored in the graph files. Temporal edges directly connect states of the same node that are at most the
maximum time offset apart (\Cref{tab:supp-recorded}), with one relation type per time offset and direction, so the relation-type bias
\(b^E_{r,k}\) of the source choice distinguishes time offsets. \Cref{tab:supp-datasets} lists all datasets. Explanations are over aggregate
graph observations and relation types, not individual trips or persons.

\begin{table*}[!htbp]
\centering
\caption{Datasets. All are hourly; targets are on the original scale of the source data. Windows: train/validation/test history windows (consecutive, so hours $=$ windows $+\,T$). Edges into each time step: self-loops, edges between nodes (OD flow between cells or zones; for sensor data the 5 nearest stations or the 8 most correlated series), and temporal edges between states of the same node. $K$ and the likelihood are those of the Full fits.}
\label{tab:supp-datasets}
\scriptsize
\setlength{\tabcolsep}{3pt}
\begin{tabular}{@{}lrllllrrll@{}}
\toprule
Dataset & Nodes & Node type & Target & Period & Between-node edges & $T$ & Windows & Likelihood & $K$ \\
\midrule
Berlin (private) & 1284 & 1-km cells & e-scooter pickups & not disclosed & OD flow & 4 & 3340/715/717 & ZINB & 12 \\
Hamburg (private) & 1172 & 1-km cells & e-scooter pickups & not disclosed & OD flow & 4 & 3340/715/717 & ZINB & 20 \\
Chicago Divvy & 409 & 1-km cells & bike-share pickups & Jan--Mar 2024 & OD flow & 4 & 1526/327/327 & ZINB & 20 \\
Jersey City Citi Bike & 35 & 1-km cells & bike-share pickups & Jan--Mar 2024 & OD flow & 4 & 1526/327/327 & ZINB & 20 \\
NYC Citi Bike & 321 & 1-km cells & bike-share pickups & Jan--Mar 2024 & OD flow & 4 & 1526/327/327 & ZINB & 20 \\
NYC Yellow Taxi & 260 & taxi zones & taxi pickups & Jan--Mar 2024 & OD flow & 4 & 1526/327/327 & ZINB & 12 \\
NYC HVFHV & 262 & taxi zones & ride-hailing pickups & Jan--Mar 2024 & OD flow & 4 & 1526/327/327 & NB & 12 \\
Washington DC Bikeshare & 368 & 1-km cells & bike-share pickups & Jan--Mar 2024 & OD flow & 4 & 1526/327/327 & ZINB & 20 \\
Beijing Air Quality & 12 & stations & PM2.5 (\(\mu\)g/m\(^3\)) & Mar 2013--Feb 2017 & 5 nearest stations & 12 & 24536/5257/5259 & Student-\(t\) & 16 \\
UCI Electricity & 128 & clients & load (kW, hourly mean) & 2014 & 8 most correlated & 12 & 6123/1312/1313 & Student-\(t\) & 12 \\
OPSD Renewables & 96 & series & solar/wind generation (MW) & 2018--2019 & 8 most correlated & 12 & 12255/2626/2627 & Student-\(t\) & 12 \\
\bottomrule
\end{tabular}
\end{table*}

\paragraph{Lag inputs and likelihood details.} Up to four lag summaries \(x_i^{\mathrm{lag}}\) of the target node
are, on OD data, the latest value, the previous value, their difference, and the window mean, and, on sensor data,
the four latest values; \(x_i^{\mathrm{last}}\) is the latest value. Both are on the scale of the target (counts or
source units). The implemented inverse links are \(\mu_i=\softplus(\eta_{i,1})+10^{-6}\),
\(\kappa_i=\softplus(\eta_{i,2})+10^{-3}\), and \(\pi_i=\sigma(\eta_{i,3})\). For ZINB, \(\pi_i\) is the probability of a structural zero, not the total probability of zero:
the NB component can also generate zeros. The overall mean is \(\mu_i\),
and the NB component has mean \(m_i=\mu_i/\max(1-\pi_i,10^{-4})\) and size \(\kappa_i\), so
\(\Var(Y_i\mid Z_i,X_i)=(1-\pi_i)(m_i+m_i^2/\kappa_i)+\pi_i(1-\pi_i)m_i^2\).

\paragraph{Gradient estimator and schedules.}
In stochastic training passes of the Full implementation, each target--concept pair draws one hard route by
Gumbel--max; backpropagation uses a straight-through softmax surrogate (optionally Gumbel--Softmax). The concept
is reparameterized given the route, as are the variational weights: with the one-hot route draw \(z_e\), its
surrogate \(\tilde q_e\), and \(\hat z_e=z_e+\tilde q_e-\operatorname{sg}(\tilde q_e)\) (sg: stop gradient),
\(C_{i,k}=\sum_{e\in\mathcal R(i)}\hat z_e\,(m_{\mathrm{src}(e),k}+s_{\mathrm{src}(e),k}\,\epsilon_{i,k})\) with
\(\epsilon_{i,k}\sim\mathcal N(0,1)\), so gradients reach the source probabilities. The concept penalty is the component
Gaussian KL averaged under the source posterior, so together with the categorical KL it is the chain-rule KL of
the paper, not the KL of the marginal mixture. Optional curricula use the deterministic concept means \(\mu^C_{i,k}\) for an
initial phase and anneal the KL weights; staged schedules can begin with a mean loss and end with likelihood
calibration epochs. Hybrid objectives add a mean-squared-error term on \(y\) or on \(\log(1+y)\).
\Cref{tab:supp-training-args} lists the prior scales and loss weights of the three Full references.

\begin{table}[!htbp]
\centering
\caption{Prior scales and loss weights of the Full fits (stored run arguments, identical for seeds 42--44). The KL weights \(\lambda_\omega,\lambda_E,\lambda_C\) multiply the weight, source, and concept KL terms of the implementation and are annealed by the schedules described above.}
\label{tab:supp-training-args}
\scriptsize
\setlength{\tabcolsep}{3pt}
\begin{tabular}{@{}llll@{}}
\toprule
 & DC & NYC & Beijing \\
\midrule
Weight prior s.d. & 1.20 & 0.80 & 0.84 \\
Concept prior s.d. & 1.50 & 1.38 & 0.50 \\
\(\lambda_\omega\) (weight KL) & \(1.0\cdot10^{-8}\) & \(7.2\cdot10^{-7}\) & \(1.9\cdot10^{-6}\) \\
\(\lambda_E\) (source KL) & \(1.0\cdot10^{-6}\) & \(5.0\cdot10^{-4}\) & \(4.4\cdot10^{-4}\) \\
\(\lambda_C\) (concept KL) & \(1.0\cdot10^{-5}\) & \(1.5\cdot10^{-4}\) & \(6.3\cdot10^{-5}\) \\
Loss & NLL & NLL $+\,w\cdot$MSE on $\log(1+y)$ & NLL $+\,w\cdot$MSE on $y$ \\
MSE weight \(w\) & -- & \(2.4\cdot10^{-2}\) & \(1.3\cdot10^{-8}\) \\
\bottomrule
\end{tabular}
\end{table}

\paragraph{Configuration provenance.}
\Cref{tab:supp-recorded} lists the configuration of every dataset (provenance in Appendix~A of the paper).
All Full fits are stored with complete run arguments and hashes.

\begin{table*}[!htbp]
\centering
\caption{Configuration of the Full fits in Table~1 (stored run arguments, identical across seeds). Max.\ offset: largest time offset of temporal edges between own states. Lag inputs: number of lag summaries of the lag correction (0: not used).}
\label{tab:supp-recorded}
\scriptsize
\setlength{\tabcolsep}{3pt}
\begin{tabular}{@{}lllccccc@{}}
\toprule
Dataset & Likelihood & \(K\)/width/layers & \(T\) & Max.\ offset & Lag inputs & Persist. & Seeds \\
\midrule
Berlin & ZINB & 12/32/4 & 4 & 2 & 0 & yes & 42--43 \\
Hamburg & ZINB & 20/128/3 & 4 & 3 & 4 & yes & 42--44 \\
Chicago Divvy & ZINB & 20/128/3 & 4 & 3 & 4 & yes & 42--44 \\
Jersey City Citi Bike & ZINB & 20/128/3 & 4 & 3 & 4 & yes & 42--44 \\
NYC Citi Bike & ZINB & 20/128/3 & 4 & 3 & 4 & yes & 42--44 \\
NYC Yellow Taxi & ZINB & 12/96/3 & 4 & 3 & 4 & yes & 42--44 \\
NYC HVFHV & NB & 12/32/2 & 4 & 1 & 4 & yes & 42--44 \\
Washington DC Bikeshare & ZINB & 20/128/3 & 4 & 3 & 4 & yes & 42--44 \\
Beijing Air Quality & Student-$t$ & 16/64/2 & 12 & 3 & 4 & yes & 42--44 \\
UCI Electricity & Student-$t$ & 12/32/4 & 12 & 3 & 2 & no & 42--44 \\
OPSD Renewables & Student-$t$ & 12/32/4 & 12 & 3 & 2 & no & 42--44 \\
\bottomrule
\end{tabular}
\end{table*}

\paragraph{Fits of Table~1.}
Table~1 reports the Full fits of all eleven datasets with seeds 42--44; Berlin has seeds 42 and
43. All 32 stored checkpoints match the hashes recorded in their result rows. Scores use 64 joint
posterior-predictive draws on 128 test windows; the NYC references of the variants in the paper are rescored with
512 draws (NLL/CRPS 1.555/3.087 instead of 1.557/3.086).

\paragraph{Baselines.}
Boosting baselines tune estimator count, learning rate, tree depth or leaves, child constraints, sampling, and
\(\ell_2\) regularization with TPE. Neural baselines tune batch size, learning rate, weight decay, hidden width,
layer count, dropout, embedding size, diffusion steps where applicable, and graph adjacency choices.

\paragraph{Scoring rules.}
We use \(\mathrm{NLL}=-N^{-1}\sum_n\log p_\theta(y_n\mid X_n)\) and
\(\mathrm{CRPS}(F,y)=\E|Y-y|-\tfrac12\E|Y-Y'|\).
Point forecasters are scored with distributions centered on their forecasts, with parameters estimated on the
training split \cite{thielmann2024namlss}: Gaussian
with scale \(\hat\sigma_{\mathrm{train}}\), or NB2 with overdispersion
\(\hat\delta_{\mathrm{train}}=\max\{(\hat v_{\mathrm{train}}-\bar y_{\mathrm{train}})/\bar y_{\mathrm{train}}^2,0\}\).
These scores compare means under shared fixed parameters.

\paragraph{Complexity and runtime.}
The encoder scales as \(O(\sum_t|\mathcal E_t|H^2)\), the source choice as \(O(\sum_iK|\mathcal S(i)|H)\), and the
additive head as \(O(\sum_iKP)\) per forward pass; posterior-predictive scoring repeats the stochastic forward pass per
draw. \Cref{tab:supp-profiling} gives measured inference costs.

\begin{table}[!htbp]
\centering
\caption{Inference profile (one RTX 4090, four CPU threads, graph in memory; median of ten repetitions after three warm-ups; seed 42). Scoring includes forecasts and NLL/CRPS; Report: uncertainty terms and one-at-a-time diagnostics, 64 draws for each of three sampling passes (joint, latent variables only, weights only). Peak at history length $T$, $2T$, $4T$ ($T$ from Table~A.1): PyTorch peak allocated GPU memory of the forward pass, not total process memory.}
\label{tab:supp-profiling}
\scriptsize
\setlength{\tabcolsep}{2.5pt}
\begin{tabular}{@{}lrrrrrr@{}}
\toprule
 & Forward & Scoring & Report & \multicolumn{3}{c}{Peak (MiB)} \\
\cmidrule(l){5-7}
Data & (ms) & (ms) & (ms) & $T$ & $2T$ & $4T$ \\
\midrule
DC & 19.46 & 855.44 & 2311.55 & 73.93 & 93.62 & 130.01 \\
Beijing & 13.05 & 701.99 & 1901.70 & 37.35 & 38.52 & 41.73 \\
\bottomrule
\end{tabular}
\end{table}

\section{Controlled Ablations and Design Controls}
\label{supp:controls}

\Cref{tab:ablation-appendix-real} lists all real-data ablations of Table~2. Every variant inherits the
configuration, split, budget, and seeds of its Full reference without variant-specific tuning; NYC uses the
512-draw rescore of the Full reference and all variants, DC and Beijing 64 draws. Each variant changes only
the named run arguments. \emph{Deterministic attention pooling}: the model class of \basemodel{}, in which each
concept is the logistic sigmoid of its softmax-weighted route scores, \(\sigma(\sum_e\beta_{e,k}s_{e,k})\) with
\(s_{e,k}=f_k(h_u)+b_{r,k}\) and \(\beta_{e,k}\propto\exp(s_{e,k})\) over the routes of the target; there is no
categorical latent route, no Gaussian concept, and no source or concept
KL. \emph{Uniform source pooling}: equal route probabilities and no source KL. \emph{Relation gates
removed}: no relation gates in the encoder. \emph{Generic MLP head}: one MLP from all concepts to the link-scale
predictors instead of the additive head. \emph{Deterministic weights}: point estimates instead of variational
weights. \emph{Lag/persistence terms removed}: no lag correction and no persistence term (not run on the synthetic
benchmark). \emph{Source KL} and \emph{concept KL removed}: the respective KL weight set to zero.
\Cref{tab:supp-n04} compares variational and deterministic weights for three training-set fractions on DC. Within the
same Full fit, ranking targets by weight uncertainty lowered the raw selective error relative to random
retention, but not relative to ranking by the predicted mean level, and errors normalized by training scale
were worse than random.
\Cref{tab:supp-n01} reports the shared-source control and \Cref{tab:supp-controls} the routed-vector, generic-MLP-head control
and a plain AGCRN with learned likelihood. The AGCRN encoder control of Table~3 has 1.69M (DC) and 0.50M
(Beijing) parameters against 0.63M and 0.10M for Full; all its fits stopped by patience.

\begin{table*}[t]
\centering
\caption{Complete real-data controlled ablations. Each variant inherits the configuration, chronological split, training budget, and seeds 42--44 of its Full reference; only the named component changes. NYC scores use the common numerically stable 512-draw checkpoint rescore, while Washington DC and Beijing use their common 64-draw posterior-predictive scores.}
\label{tab:ablation-appendix-real}
\tiny
\setlength{\tabcolsep}{3pt}
\renewcommand{\arraystretch}{0.82}
\begin{tabular}{@{}llrrrr@{}}
\toprule
Dataset & Variant & NLL $\downarrow$ & CRPS $\downarrow$ & MAE $\downarrow$ & $R^2$ $\uparrow$ \\
\midrule
Washington DC & Full \model{} & 0.794 {\scriptsize $\pm$ 0.000} & 0.524 {\scriptsize $\pm$ 0.000} & 0.766 {\scriptsize $\pm$ 0.002} & 0.805 {\scriptsize $\pm$ 0.005} \\
 & Deterministic attention pooling & 0.959 {\scriptsize $\pm$ 0.000} & 0.685 {\scriptsize $\pm$ 0.001} & 1.009 {\scriptsize $\pm$ 0.006} & 0.715 {\scriptsize $\pm$ 0.004} \\
 & Uniform source pooling & 0.797 {\scriptsize $\pm$ 0.002} & 0.532 {\scriptsize $\pm$ 0.003} & 0.786 {\scriptsize $\pm$ 0.006} & 0.796 {\scriptsize $\pm$ 0.002} \\
 & $-$ relation gates & 0.813 {\scriptsize $\pm$ 0.012} & 0.559 {\scriptsize $\pm$ 0.010} & 0.821 {\scriptsize $\pm$ 0.015} & 0.780 {\scriptsize $\pm$ 0.005} \\
 & Generic MLP head & 0.793 {\scriptsize $\pm$ 0.001} & 0.518 {\scriptsize $\pm$ 0.003} & 0.762 {\scriptsize $\pm$ 0.004} & 0.814 {\scriptsize $\pm$ 0.002} \\
 & Deterministic weights & 0.791 {\scriptsize $\pm$ 0.000} & 0.511 {\scriptsize $\pm$ 0.003} & 0.751 {\scriptsize $\pm$ 0.003} & 0.816 {\scriptsize $\pm$ 0.006} \\
 & $-$ lag/persistence terms & 0.800 {\scriptsize $\pm$ 0.002} & 0.541 {\scriptsize $\pm$ 0.005} & 0.788 {\scriptsize $\pm$ 0.007} & 0.775 {\scriptsize $\pm$ 0.008} \\
 & $-$ source KL & 0.796 {\scriptsize $\pm$ 0.002} & 0.530 {\scriptsize $\pm$ 0.007} & 0.776 {\scriptsize $\pm$ 0.008} & 0.796 {\scriptsize $\pm$ 0.010} \\
 & $-$ concept KL & 0.803 {\scriptsize $\pm$ 0.006} & 0.539 {\scriptsize $\pm$ 0.007} & 0.786 {\scriptsize $\pm$ 0.006} & 0.794 {\scriptsize $\pm$ 0.002} \\
\addlinespace
NYC Yellow Taxi & Full \model{} & 1.555 {\scriptsize $\pm$ 0.010} & 3.087 {\scriptsize $\pm$ 0.031} & 4.366 {\scriptsize $\pm$ 0.026} & 0.929 {\scriptsize $\pm$ 0.000} \\
 & Deterministic attention pooling & 1.690 {\scriptsize $\pm$ 0.000} & 3.632 {\scriptsize $\pm$ 0.028} & 4.586 {\scriptsize $\pm$ 0.009} & 0.925 {\scriptsize $\pm$ 0.001} \\
 & Uniform source pooling & 1.565 {\scriptsize $\pm$ 0.004} & 3.411 {\scriptsize $\pm$ 0.305} & 4.411 {\scriptsize $\pm$ 0.003} & 0.928 {\scriptsize $\pm$ 0.001} \\
 & $-$ relation gates & 1.581 {\scriptsize $\pm$ 0.005} & 3.236 {\scriptsize $\pm$ 0.054} & 4.528 {\scriptsize $\pm$ 0.058} & 0.924 {\scriptsize $\pm$ 0.003} \\
 & Generic MLP head & 1.534 {\scriptsize $\pm$ 0.008} & 2.940 {\scriptsize $\pm$ 0.058} & 4.108 {\scriptsize $\pm$ 0.063} & 0.937 {\scriptsize $\pm$ 0.002} \\
 & Deterministic weights & 1.521 {\scriptsize $\pm$ 0.004} & 2.883 {\scriptsize $\pm$ 0.053} & 4.138 {\scriptsize $\pm$ 0.081} & 0.936 {\scriptsize $\pm$ 0.003} \\
 & $-$ lag/persistence terms & 1.650 {\scriptsize $\pm$ 0.046} & 4.732 {\scriptsize $\pm$ 0.647} & 6.557 {\scriptsize $\pm$ 0.997} & 0.802 {\scriptsize $\pm$ 0.009} \\
 & $-$ source KL & 1.554 {\scriptsize $\pm$ 0.008} & 3.142 {\scriptsize $\pm$ 0.074} & 4.392 {\scriptsize $\pm$ 0.099} & 0.928 {\scriptsize $\pm$ 0.004} \\
 & $-$ concept KL & 1.578 {\scriptsize $\pm$ 0.019} & 3.174 {\scriptsize $\pm$ 0.065} & 4.410 {\scriptsize $\pm$ 0.101} & 0.928 {\scriptsize $\pm$ 0.003} \\
\addlinespace
Beijing Air Quality & Full \model{} & 3.746 {\scriptsize $\pm$ 0.007} & 7.229 {\scriptsize $\pm$ 0.105} & 9.470 {\scriptsize $\pm$ 0.105} & 0.964 {\scriptsize $\pm$ 0.001} \\
 & Deterministic attention pooling & 3.964 {\scriptsize $\pm$ 0.006} & 7.935 {\scriptsize $\pm$ 0.098} & 9.881 {\scriptsize $\pm$ 0.123} & 0.961 {\scriptsize $\pm$ 0.001} \\
 & Uniform source pooling & 3.753 {\scriptsize $\pm$ 0.008} & 7.262 {\scriptsize $\pm$ 0.064} & 9.538 {\scriptsize $\pm$ 0.074} & 0.963 {\scriptsize $\pm$ 0.001} \\
 & $-$ relation gates & 3.741 {\scriptsize $\pm$ 0.007} & 7.170 {\scriptsize $\pm$ 0.011} & 9.426 {\scriptsize $\pm$ 0.025} & 0.964 {\scriptsize $\pm$ 0.000} \\
 & Generic MLP head & 3.751 {\scriptsize $\pm$ 0.002} & 7.292 {\scriptsize $\pm$ 0.075} & 9.558 {\scriptsize $\pm$ 0.049} & 0.963 {\scriptsize $\pm$ 0.001} \\
 & Deterministic weights & 3.740 {\scriptsize $\pm$ 0.006} & 7.192 {\scriptsize $\pm$ 0.076} & 9.460 {\scriptsize $\pm$ 0.067} & 0.964 {\scriptsize $\pm$ 0.001} \\
 & $-$ lag/persistence terms & 3.902 {\scriptsize $\pm$ 0.064} & 8.485 {\scriptsize $\pm$ 0.690} & 11.465 {\scriptsize $\pm$ 0.811} & 0.952 {\scriptsize $\pm$ 0.006} \\
 & $-$ source KL & 3.753 {\scriptsize $\pm$ 0.015} & 7.293 {\scriptsize $\pm$ 0.155} & 9.554 {\scriptsize $\pm$ 0.130} & 0.963 {\scriptsize $\pm$ 0.001} \\
 & $-$ concept KL & 3.738 {\scriptsize $\pm$ 0.023} & 7.196 {\scriptsize $\pm$ 0.124} & 9.442 {\scriptsize $\pm$ 0.128} & 0.964 {\scriptsize $\pm$ 0.001} \\
\bottomrule
\end{tabular}
\end{table*}

\begin{table}[!htbp]
\centering
\caption{Variational (Full) versus deterministic weights on DC for three training-set fractions (seeds 42--44; 384 joint draws, 128 test windows). Deterministic weights keep stochastic latent routes and concepts. Lower is better; deterministic weights win NLL, CRPS, and the 90\% interval score in all nine seed/fraction pairs.}
\label{tab:supp-n04}
\scriptsize
\setlength{\tabcolsep}{2.5pt}
\begin{tabular}{@{}lrrrrrrr@{}}
\toprule
 & \multicolumn{2}{c}{NLL} & \multicolumn{2}{c}{CRPS} & \multicolumn{2}{c}{IS\,90} & Det.\ better \\
\cmidrule(lr){2-3}\cmidrule(lr){4-5}\cmidrule(lr){6-7}
Training windows & Full & Det. & Full & Det. & Full & Det. & (pairs) \\
\midrule
381 (25\%) & 0.835 & 0.807 & 0.581 & 0.538 & 4.865 & 4.466 & 3/3 \\
762 (50\%) & 0.800 & 0.793 & 0.540 & 0.514 & 4.497 & 4.290 & 3/3 \\
1526 (100\%) & 0.793 & 0.791 & 0.523 & 0.510 & 4.329 & 4.251 & 3/3 \\
\bottomrule
\end{tabular}
\end{table}

\begin{table}[!htbp]
\centering
\caption{Concept-specific versus shared source distributions (DC, Beijing; seeds 42--44; 64 draws). Paired difference shared minus specific; positive values favor concept-specific source choice. SD over three seed pairs.}
\label{tab:supp-n01}
\scriptsize
\setlength{\tabcolsep}{2.5pt}
\begin{tabular}{@{}llrrr@{}}
\toprule
Data & Head & NLL mean (SD) & NLL $>0$ & CRPS mean (SD) \\
\midrule
DC & additive & 0.0102 (0.0182) & 2/3 & 0.0200 (0.0353) \\
 & generic MLP & 0.0064 (0.0161) & 1/3 & 0.0124 (0.0340) \\
Beijing & additive & 0.0011 (0.0101) & 1/3 & 0.0158 (0.0865) \\
 & generic MLP & $-0.0042$ (0.0096) & 1/3 & $-0.0289$ (0.0777) \\
\bottomrule
\end{tabular}
\end{table}

\begin{table}[!htbp]
\centering
\caption{Full versus a concept-free control and a plain AGCRN (seeds 42--44; 64 draws; matched budgets). Routed vectors, generic MLP head (as in Table~3): routed vectors into one generic MLP head (no concepts, no additive head). AGCRN (likelihood): plain AGCRN with a matched learned likelihood. Not capacity-matched.}
\label{tab:supp-controls}
\scriptsize
\setlength{\tabcolsep}{2.5pt}
\begin{tabular}{@{}llrrrr@{}}
\toprule
 &  &  &  & \multicolumn{2}{c}{Full better} \\
\cmidrule(l){5-6}
Data & Model & NLL & CRPS & NLL & CRPS \\
\midrule
DC & Full & 0.794 & 0.524 & -- & -- \\
 & Routed vectors, generic MLP head & 0.813 & 0.558 & 3/3 & 3/3 \\
 & AGCRN (likelihood) & 0.919 & 0.660 & 3/3 & 3/3 \\
\midrule
Beijing & Full & 3.746 & 7.229 & -- & -- \\
 & Routed vectors, generic MLP head & 3.784 & 7.433 & 2/3 & 2/3 \\
 & AGCRN (likelihood) & 3.960 & 7.842 & 3/3 & 3/3 \\
\bottomrule
\end{tabular}
\end{table}

\section{Source Fidelity}
\label{supp:fidelity}

\paragraph{Protocol.} The protocol was frozen before test evaluation. Fits: the nine Full fits (DC, NYC,
Beijing; seeds 42--44). Windows: the test period is split into eight chronological blocks, and three
consecutive windows at each block center are used (24 windows). Ranking: per target, candidate encoded states are
ranked by their source probability averaged over all concepts, summing routes into the same state; labels are not
used. Encoded deletion: all routes of the selected states are removed for all concepts and the remaining
probabilities renormalized; encoded states, lag correction, and persistence term remain fixed; nominal fractions 5,
10 (as in the paper), 20, and 40\%, with at least one state and at most half of the support. Control sets: 16 sets of non-top
states with the same number of distinct states, matched hierarchically on relation type, time, and edge-weight bin,
then relation and time, relation, time, and finally only the support; the realized share of each matching level is
recorded, so control sets are not all relation- and time-matched. Control sets are disjoint from the top set, not
necessarily from each other, and the number of deleted routes can differ (in the NYC validation windows of the
posterior-predictive validation check below, top deletion removed 0.9--4.6\% more routes than the average control set). Raw replacement: for 24 fixed OD targets per dataset (all 12
Beijing targets) in the middle window of each block, the raw values of the selected nodes are replaced by training
means of the same node and hour, value-dependent features and paths are recomputed, and the encoder is re-run;
topology, other channels, and exogenous inputs stay fixed. Scores: exact conditional NLL in float64 and
conditional CRPS as a U-statistic from 1024 draws of the conditional distribution (256-draw prefix as sensitivity) of the posterior-mean
forward pass. Aggregation: means over control sets, targets, and windows within each block, then over seeds; 95\%
percentile intervals from 5000 bootstrap resamples of the eight block means, conditional on these fits and windows.

\begin{table}[!htbp]
\centering
\caption{Source fidelity on the Full fits (seeds 42--44), nominal 10\% deletion or replacement, posterior-mean (conditional) scores. Contrast: loss after top deletion minus loss after a source-count-matched control deletion (mean over 16 control sets); 95\% percentile intervals from 5000 bootstrap resamples of eight time-block means. Encoded: top encoded states removed from source choice. Raw: raw values of top-source nodes replaced by training node/hour means, encoder recomputed. Realized: mean share of candidate states actually deleted or replaced (at least one state per target, so above the nominal 10\%).}
\label{tab:supp-fidelity}
\scriptsize
\setlength{\tabcolsep}{2.5pt}
\begin{tabular}{@{}llccr@{}}
\toprule
Type & Data & NLL contrast [95\% CI] & CRPS contrast [95\% CI] & Realized \\
\midrule
Encoded & DC & 0.0168 [0.0010, 0.0435] & 0.0120 [0.0036, 0.0220] & 21.9\% \\
 & NYC & 0.0018 [$-0.0054$, 0.0080] & 0.0495 [0.0140, 0.0920] & 15.7\% \\
 & Beijing & 0.0065 [$-0.0027$, 0.0154] & 0.0313 [0.0018, 0.0640] & 14.8\% \\
\midrule
Raw & DC & $-0.0028$ [$-0.0139$, 0.0064] & $-0.0071$ [$-0.0498$, 0.0251] & 21.7\% \\
 & NYC & $-0.0272$ [$-0.0952$, 0.0232] & 0.0008 [$-0.5057$, 0.5147] & 18.4\% \\
 & Beijing & 4.70 [3.81, 5.52] & 52.36 [32.35, 79.89] & 15.1\% \\
\bottomrule
\end{tabular}
\end{table}

\begin{table}[!htbp]
\centering
\caption{Encoded-deletion NLL contrast per seed (posterior-mean scores); dataset means in Table~\ref{tab:supp-fidelity}. Top and control deltas: mean loss increase over the intact model.}
\label{tab:supp-fidelity-seeds}
\scriptsize
\setlength{\tabcolsep}{2.5pt}
\begin{tabular}{@{}lrrrrrrr@{}}
\toprule
 & \multicolumn{3}{c}{NLL contrast by seed} & \multicolumn{2}{c}{$\Delta$NLL} & \multicolumn{2}{c}{$\Delta$CRPS} \\
\cmidrule(lr){2-4}\cmidrule(lr){5-6}\cmidrule(l){7-8}
Data & 42 & 43 & 44 & Top & Control & Top & Control \\
\midrule
DC & 0.02945 & 0.02917 & $-0.00831$ & 0.03084 & 0.01407 & 0.02114 & 0.00918 \\
NYC & $-0.00020$ & 0.00058 & 0.00505 & 0.00286 & 0.00105 & 0.05058 & 0.00111 \\
Beijing & 0.00544 & 0.00775 & 0.00616 & 0.00708 & 0.00063 & 0.03180 & 0.00054 \\
\bottomrule
\end{tabular}
\end{table}

\paragraph{Further fidelity results.} Top deletion worsens both scores relative to the intact model on
average, not only less than control sets improve them (\Cref{tab:supp-fidelity-seeds}). On DC, the NLL contrast reverses sign for seed 44. With 256 instead of 1024 draws,
the encoded CRPS contrasts are 0.0120, 0.0494, and 0.0318, with intervals above zero. The raw-replacement contrast on
Beijing is large, but after restricting to strictly relation- and time-matched control sets on blocks shared by all
seeds only 12 of 288 Beijing cases remain, and the interval includes zero (0.0090 [\(-0.0066\), 0.0246]).

\paragraph{Earlier masking test.} A diagnostic of an earlier version of this study (\Cref{tab:additional-diagnostics}) masked the union of
top-ranked nodes over all targets of a window and compared it with random masks. We could reconstruct this test
for the three Berlin fits of \basemodel{} (eight windows each, fraction 0.2); the other nine original checkpoints use a
pooling mode that the available code no longer supports, and no per-window mask records were saved. Over the 24
windows, top and random node masks overlap with mean Jaccard 0.942 (seed means 0.912, 0.962, 0.953; edges 0.876);
they cover 32.1\% and 32.6\% of all nodes, and in 92.3\% of random draws the fallback to matched pools also
selected top edges. Intact and top-mask NLL reproduce stored values within \(4\cdot10^{-8}\), random-mask NLL within
\(7\cdot10^{-4}\).

\paragraph{Strict raw replacement on NYC.} A stricter raw-value test required, on validation, enough supported
candidates and runtime; only NYC qualified. Of 576 seed--target--window cases, 137 had strictly matched control sets;
blocks needed at least two cases per seed, leaving 124 cases in five shared blocks, below the six blocks required
for an interval. With 128 draws, the mean top-minus-control contrasts are \(-0.0001\) (NLL) and \(-0.0002\) (CRPS).

The source-deletion experiment evaluates the posterior-mean forward pass used to construct the local
report. In a separate validation check for posterior-predictive fidelity, we observed extreme draws on
NYC. The top-versus-random CRPS contrast missed the precision criterion even at 2048 draws per stream.
We therefore did not run this comparison on the test set.

\section{Concept Stability and Concept Count}
\label{supp:stability}

\Cref{tab:supp-stability} details the stability analysis of Section~7.5. Proxy descriptors (latest own value,
recent change, neighbor-history mean, training node mean, time of day) were fixed in advance; for each concept the
strongest validation association was frozen and re-evaluated on test. Mean absolute test associations are 0.592,
0.465, and 0.886 on DC, NYC, and Beijing, all with the validation sign; on Beijing all 48 concepts of the three fits
choose the same proxy (neighbor-history mean). Correlations of summed concept contributions are not agreement in magnitude: on
Beijing the normalized absolute errors of the summed concept contributions are 0.122, 0.066, and 0.444 and the sign agreement
0.926, 0.931, and 0.787; the DC zero-inflation parameter has error 1.116 and sign agreement 0.452.
\Cref{tab:supp-k} gives the concept-count sweeps.

\begin{table}[!htbp]
\centering
\caption{Seed stability of the Full fits after validation-only matching (Hungarian, absolute correlation, sign alignment on 48 validation windows); test correlations on 24 windows, averaged over pairs of fits. Random: same statistic for random concept assignments. Node-centered r: concept correlation after subtracting each node's validation mean. Source cos.: cosine similarity of the route-probability vectors of matched concepts. Eff.\ rank: exponential of the entropy of the normalized eigenvalues of the correlation matrix of validation concept values, out of $K$ active concepts. Effect r: signed effects, averaged over concepts and the three distribution parameters. Summed contributions exclude intercept, lag correction, and persistence term. Parameters: mean/size/zero-inflation (DC, NYC) and location/scale/degrees of freedom (Beijing).}
\label{tab:supp-stability}
\scriptsize
\setlength{\tabcolsep}{2.5pt}
\begin{tabular}{@{}lrrrrrr@{}}
\toprule
Data & Concept $r$ & Random $r$ & Node-centered $r$ & Effect $r$ & Source cos. & Eff.\ rank/$K$ \\
\midrule
DC & 0.721 & 0.460 & 0.584 & 0.396 & 0.427 & 6.00/20 \\
NYC & 0.616 & 0.436 & 0.464 & 0.476 & 0.389 & 4.55/12 \\
Beijing & 0.873 & 0.845 & 0.876 & 0.045 & 0.878 & 1.84/16 \\
\bottomrule
\end{tabular}
\end{table}

\begin{table}[!htbp]
\centering
\caption{Seed stability, continued: effect correlations per distribution parameter and summed concept contributions.}
\label{tab:supp-stability-b}
\scriptsize
\setlength{\tabcolsep}{2.5pt}
\begin{tabular}{@{}lrrrrrr@{}}
\toprule
 & \multicolumn{3}{c}{Effect $r$} & \multicolumn{3}{c}{Summed-contribution $r$} \\
\cmidrule(lr){2-4}\cmidrule(l){5-7}
Data & Par.\ 1 & Par.\ 2 & Par.\ 3 & Par.\ 1 & Par.\ 2 & Par.\ 3 \\
\midrule
DC & 0.604 & 0.522 & 0.063 & 0.990 & 0.980 & 0.196 \\
NYC & 0.542 & 0.531 & 0.354 & 0.883 & 0.960 & 0.663 \\
Beijing & 0.079 & 0.069 & $-0.014$ & 0.998 & 0.997 & 0.984 \\
\bottomrule
\end{tabular}
\end{table}

\begin{table}[!htbp]
\centering
\caption{Concept-count sweeps (new fits, three seeds per K; posterior-predictive scores with 64 draws on 128 test windows). The validation NLL column is the selection criterion of these sweeps; K=20 (DC) and K=16 (Beijing) are the historical references.}
\label{tab:supp-k}
\scriptsize
\setlength{\tabcolsep}{2.5pt}
\begin{tabular}{@{}lrrrr@{}}
\toprule
Data & $K$ & Val.\ NLL & Test NLL & Test CRPS \\
\midrule
DC & 10 & 0.7677 & 0.800 & 0.540 \\
 & 20 & 0.7642 & 0.794 & 0.524 \\
 & 40 & 0.7643 & 0.797 & 0.525 \\
\midrule
Beijing & 8 & 3.7027 & 3.739 & 7.180 \\
 & 16 & 3.7038 & 3.746 & 7.229 \\
 & 32 & 3.7096 & 3.744 & 7.162 \\
\bottomrule
\end{tabular}
\end{table}

\section{Further Baselines}
\label{supp:baselines}

Chronos-2 (\texttt{amazon/chronos-2}, fixed revision) was run zero-shot with its official API; quantiles were used
as returned, without sorting or clipping. Its short-context quantiles cross in many rows but by at most
\(1.2\cdot10^{-7}\) on DC; crossing magnitudes reach 0.04 (DC, 512-step context) and 1.07 (Beijing, 512-step context). The coverage of Full
is not uniformly better; for discrete counts exact nominal coverage is not generally attainable. With a
64-draw prefix, Full pinball losses are 0.2888 and 3.9399, with unchanged ranking. Ensembles improve both scores
over the mean of their single members for all three families and draw budgets; Beijing coverage is sensitive to the
number of draws (Full ensemble 90\% coverage 0.868, 0.879, 0.887 at 96, 192, 384 draws).

\begin{table}[!htbp]
\centering
\caption{Zero-shot Chronos-2 versus the Full fits on the same 128 test windows and all nodes: mean pinball loss over nine quantiles (not CRPS) and empirical 80\% interval coverage. Full: mean of three fits, 256 joint draws. Chronos-2 sees only the target series; short context equals the Full history window (4 time steps on DC, 12 on Beijing).}
\label{tab:supp-chronos}
\scriptsize
\setlength{\tabcolsep}{2.5pt}
\begin{tabular}{@{}lrrrrrr@{}}
\toprule
 & \multicolumn{3}{c}{Mean pinball loss} & \multicolumn{3}{c}{80\% coverage} \\
\cmidrule(lr){2-4}\cmidrule(l){5-7}
Data & Full & Chr.\ short & Chr.\ 512 & Full & Chr.\ short & Chr.\ 512 \\
\midrule
DC & 0.286 & 0.432 & 0.254 & 0.943 & 0.899 & 0.855 \\
Beijing & 3.912 & 4.157 & 3.974 & 0.780 & 0.796 & 0.767 \\
\bottomrule
\end{tabular}
\end{table}

\begin{table}[!htbp]
\centering
\caption{Equal-weight three-member ensembles (seeds 42--44; 384 draws in total, 128 per member) on 128 test windows. Deterministic weights: Full architecture with deterministic weights. AGCRN: plain AGCRN with a learned likelihood (not the encoder control). Families differ in capacity and inputs.}
\label{tab:supp-ensembles}
\scriptsize
\setlength{\tabcolsep}{2.5pt}
\begin{tabular}{@{}llrrrrr@{}}
\toprule
Data & Model & NLL & CRPS & Cov.\,90 & Width\,90 & IS\,90 \\
\midrule
DC & Full & 0.792 & 0.521 & 0.971 & 2.836 & 4.297 \\
 & Deterministic weights & 0.786 & 0.503 & 0.970 & 2.731 & 4.171 \\
 & AGCRN & 0.908 & 0.654 & 0.968 & 4.413 & 5.851 \\
\midrule
Beijing & Full & 3.741 & 7.188 & 0.887 & 41.352 & 69.918 \\
 & Deterministic weights & 3.736 & 7.159 & 0.887 & 40.327 & 69.460 \\
 & AGCRN & 3.951 & 7.807 & 0.798 & 27.335 & 92.347 \\
\bottomrule
\end{tabular}
\end{table}

\section{Synthetic Benchmark}
\label{supp:synthetic}

\paragraph{Generator.} The benchmark uses 2048 hourly time steps on an \(8\times8\) grid with deterministic masks for a
central demand region, an event zone, and a commute corridor. For each time step it creates periodic features, event
intensity \(e_t\), weather pressure \(w_t\), commute pulse \(p_t\), demand \(d_{t,v}\), and supply \(s_{t,v}\). The planted
concepts are \(c_{t,v,1}=\log(1+d_{t-1,v})(0.35+0.65m^{\mathrm{center}}_v)\), the log mean demand of the four grid
neighbors \(c_{t,v,2}\), \(c_{t,v,3}=e_tm^{\mathrm{event}}_v\), \(c_{t,v,4}=p_tm^{\mathrm{corr}}_v\), and
\(c_{t,v,5}=[\log(1+s_{t-1,v})-\log(2+d_{t-1,v})]_+\). Counts are Gamma--Poisson (negative binomial) with
\(\log\mu_{t,v}=b_v+\delta_{\mathrm{week}}\mathrm{weekend}_t+\delta_ww_t+\sum_{k=1}^{5}\phi_k(c_{t,v,k})
+\delta_{\mathrm{reb}}\tanh([d_{t-1,v}-d_{t-2,v}]_+)\). The truth file stores concepts, effects, planted sources,
means, dispersion, and aleatoric standard deviations.

\begin{figure}[t]
\centering
\includegraphics[width=0.68\columnwidth]{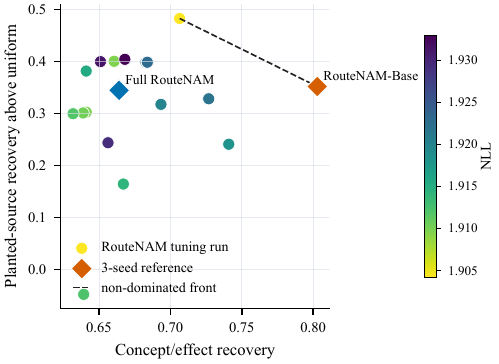}
\caption{Synthetic tuning sweep. Dots: single tuning runs of \model{}, colored by predictive NLL; diamonds: the three-seed reference fits of \basemodel{} and \model{}. x-axis: mean of the mean absolute planted-concept and planted-effect correlations. y-axis: mean of two source-recovery lifts above uniform selection, planted-source mass and top-1 hit rate; it is therefore not the planted-source mass reported in the paper (0.344 versus 0.285). Dashed: non-dominated front over all points. The references differ in capacity and budget and are not a controlled ablation; on this axis they lie close together.}
\Description{Scatter plot of synthetic tuning configurations showing the arithmetic mean of mean absolute planted-concept and planted-effect correlations on the x-axis and planted-source recovery above random on the y-axis, with a dashed non-dominated front.}
\label{fig:synthetic-tradeoff-pareto}
\end{figure}

\paragraph{Reference configurations.} The Full configuration uses eight concepts, width 128, three graph layers,
effect networks of width 64 with two layers, NB likelihood, pure NLL training, learning rate \(7\cdot10^{-4}\), weight
decay \(3\cdot10^{-5}\), KL weights \(10^{-6}\) (weights), \(10^{-5}\) (concepts), and \(10^{-6}\) (latent routes),
edge-weighted source prior, and temperature \(\tau_E=0.2\). The comparator \basemodel{} uses deterministic attention
weights over the routes instead of the latent route (Section~6 of the paper) and was configured and trained
separately. \Cref{fig:synthetic-tradeoff-pareto} shows recovery across tuning configurations; the two highlighted
references differ in capacity and budget and are not a controlled ablation. \Cref{tab:synthetic-shift-response} gives the shift diagnostics.

\begin{table}[H]
\vspace{-0.6\baselineskip}
\centering
\setlength{\abovecaptionskip}{0pt}
\setlength{\belowcaptionskip}{0pt}
\caption{Synthetic distribution-shift benchmark, seeds 42--44. Shifts are demand/supply \(\times1.55\),
higher event frequency, and thinning \(p=0.45\), all with in-distribution normalization. NLL, CRPS, coverage, and
width use shared variance calibration; epistemic standard deviation and source entropy are uncalibrated
model diagnostics.}
\label{tab:synthetic-shift-response}
\tiny
\setlength{\tabcolsep}{1.8pt}
\renewcommand{\arraystretch}{0.64}
\begin{tabular}{@{}llrrrrrr@{}}
\toprule
Shift & Model & NLL & CRPS & 95\% cov. & Width & Epi. std. & Src. entropy \\
\midrule
In-distribution test & \model{} & 1.999 & 1.334 & 0.983 & 12.761 & 0.758 & 0.571 \\
In-distribution test & \basemodel{} & 2.065 & 1.378 & 0.988 & 14.239 & 0.023 & 0.849 \\
Demand shock & \model{} & 2.438 & 2.189 & 0.951 & 17.525 & 1.237 & 0.512 \\
Demand shock & \basemodel{} & 2.503 & 2.373 & 0.943 & 17.633 & 0.027 & 0.855 \\
Event regime & \model{} & 2.024 & 1.348 & 0.983 & 12.677 & 0.761 & 0.571 \\
Event regime & \basemodel{} & 2.090 & 1.402 & 0.989 & 14.358 & 0.023 & 0.853 \\
Sparsity shift & \model{} & 1.556 & 0.846 & 0.986 & 8.329 & 0.380 & 0.693 \\
Sparsity shift & \basemodel{} & 1.583 & 0.874 & 0.989 & 9.724 & 0.017 & 0.839 \\
\bottomrule
\end{tabular}
\vspace{-0.8\baselineskip}
\end{table}
For \model{}, the seed-wise epistemic-standard-deviation ratios relative to in-distribution are
1.630{\scriptsize\,{$\pm$}\,0.020}, 1.005{\scriptsize\,{$\pm$}\,0.014}, and
0.503{\scriptsize\,{$\pm$}\,0.030} for the demand shock, the event regime, and the sparsity shift. Normalizing
each seed's mean epistemic standard deviation by its predictive mean gives corresponding ratios of
1.112{\scriptsize\,{$\pm$}\,0.003}, 1.011{\scriptsize\,{$\pm$}\,0.017}, and
0.973{\scriptsize\,{$\pm$}\,0.054}.

\paragraph{Recovery under source redundancy.} Eighteen further fits cover three levels of source redundancy (spatial
innovation correlation \(\rho=0\), 0.5, 0.95, which makes neighboring candidate states increasingly
interchangeable), three
training seeds per level, and Full and deterministic weights, on one data trajectory per level (not 18 independent
datasets). Matching and concept signs are fixed on validation; effect signs are never flipped. Across the 15 cells
of planted concept and regime, Full's mean matched-concept correlations range from 0.52 to 0.83 and its correlations of effects on the mean predictor from \(-0.17\) to 0.85. The second planted concept (neighbor demand) has positive concept and effect
association and positive planted-source mass lift in all regimes; the signed effect of the third (event-zone pulse)
changes sign across seeds in every regime. Planted-source mass lift is
not monotone in redundancy. Full minus deterministic NLL is \(-0.0058\), \(+0.0034\), and \(+0.0001\) from low to high
redundancy.

\section{Diagnostics of an Earlier Version}
\label{supp:diagnostics}

\Cref{tab:additional-diagnostics} reproduces diagnostics of an earlier version of this study with corrected
labels and unchanged values. Its source-masking row is the test discussed in Section~\ref{supp:fidelity}.

\begin{table*}[!htbp]
\centering
\caption{Additional diagnostics of an earlier version of this study, values unchanged. Entries without a model name summarize the outputs evaluated in that version; comparator entries are scoped to \basemodel{} artifacts. Revised labels: ``sorted-profile r'' correlates sorted contribution profiles, which discards concept identity; ``mean top-1 source probability'' is the average probability of the highest-ranked source, not agreement between seeds.}
\label{tab:additional-diagnostics}
\tiny
\setlength{\tabcolsep}{2pt}
\renewcommand{\arraystretch}{0.74}
\begin{tabularx}{\textwidth}{@{}p{0.18\textwidth}p{0.27\textwidth}X@{}}
\toprule
Check & Result & Reading \\
\midrule
Graph perturbations & OD rewire $\Delta$MAE 1.569; $\Delta R^2$ -0.107; $\Delta$NLL 0.334; OD temporal-drop $\Delta$NLL 0.215; sensor structural-drop $\Delta$NLL 4.564 & Forecast scores deteriorate after edge-type-preserving rewiring or relation removal. \\
Final base comparator & $R^2$ 0.732 {\scriptsize $\pm$ 0.002}; concept/effect 0.816 {\scriptsize $\pm$ 0.005}/0.790 {\scriptsize $\pm$ 0.008}; cov95 0.948 {\scriptsize $\pm$ 0.003}; event-shift epi. ratio 2.013 {\scriptsize $\pm$ 0.874}; source/top-1 lift 0.285 {\scriptsize $\pm$ 0.025}/0.419 {\scriptsize $\pm$ 0.033} & The final \basemodel{} comparator has stronger concept/effect recovery and posterior uncertainty but lower planted-source recovery lifts. \\
OD zero-rate calibration & 10 groups; mean abs. zero-rate error 0.015; max 0.073 & Model-implied zero probabilities from the selected NB/ZINB likelihoods track aggregate zero rates closely. \\
Calibration checks & OD PIT-KS med. 0.014; cov95 0.961; rel. MAE 0.106; sensor PIT-KS med. 0.203; cov95 0.937 & Calibration checks complement average NLL/CRPS with PIT, coverage, and reliability summaries. \\
Real-data stability & sorted-profile r 0.911; mean top-1 source probability 0.698; effective sources 2.813; cosine 0.786; top-5 overlap 0.857; JSD 0.122 & Sorted contribution profiles and source maps are similar across seeds on shared windows; this is not concept-level stability (\Cref{tab:supp-stability}). \\
Real-data proxy alignment & Berlin \(R^2=0.801\), 7/12 matches; \(|\text{target-lag}|\) 0.814; \(|\text{neighbor-lag}|\) 0.714; Chicago public \(R^2=0.784\), 9/16 matches; \(|\text{hotspot}|\) 0.802; \(|\text{neighbor-lag}|\) 0.686 & Several latent concepts correlate with predefined observable mobility descriptors on the Berlin and public Chicago Divvy checkpoints; these associations do not establish unique semantic meanings. \\
Sensor scale calibration & Student-$t$ rel. MAE 0.048; cov95 0.915; PIT-KS 0.160 & These metrics summarize continuous-target reliability after validation-set scale and tail calibration on the contextual sensor datasets. \\
Concept-count sensitivity & synthetic best recovery at $K=8$; concept 0.774; effect 0.738; top-1 planted-source recovery 0.698 & A controlled synthetic sweep checks that explanation recovery remains in a stable range across concept budgets. \\
\basemodel{} perturbation diagnostics & concept-null $\Delta$NLL top 0.116 vs random 0.048; source-mask top 0.061 vs random 0.062; sorted-profile r 0.924 & \basemodel{} concept nulling separates top from random concepts; the source-masking comparison does not separate top from random masks (Section~S5). \\
\bottomrule
\end{tabularx}
\end{table*}

\section{NYC Case Details}
\label{supp:nyc}

The case coordinates (target zone, 2024-03-19 18:00) were fixed before the report was computed. Figure~2 shows
the concept with the largest contribution to the size predictor; all concepts of all three fits are kept in the stored
report. \Cref{tab:supp-nyc} summarizes the three fits: lag correction and persistence
dominate the mean predictor in each, while concept indices and source allocations differ between fits.

\begin{table}[!htbp]
\centering
\caption{NYC case (target zone, 2024-03-19 18:00) for all three Full fits in the posterior-mean forward pass. Prespecified concept: largest absolute zero-anchored mean-link contribution (not the concept of Figure~2, which has the largest size-link contribution). Closure: maximum absolute error of the link-scale ledger. Concept indices are not comparable across fits.}
\label{tab:supp-nyc}
\scriptsize
\setlength{\tabcolsep}{3pt}
\begin{tabular}{@{}rrrrrr@{}}
\toprule
Seed & Cond.\ mean & Lag+persist. & Prespec.\ concept & Its mean/size effect & Closure \\
\midrule
42 & 584.4 & 582.2 & 6 & $+0.39$ / $+0.71$ & 0.0e+00 \\
43 & 581.5 & 578.8 & 4 & $+0.61$ / $+0.61$ & 1.9e-06 \\
44 & 595.5 & 591.4 & 0 & $+2.65$ / $+0.06$ & 0.0e+00 \\
\bottomrule
\end{tabular}
\end{table}

\section{Worked Examples and Further Visualizations}
\label{supp:examples}

This section extends Appendix~B of the paper. Every panel is drawn from stored reports or stored
predictive draws of the Full fits (generator \texttt{tools/build\_supp\_explanations.py}); nothing was
retrained or re-scored. Grouped source probabilities are exact event probabilities of the latent route
(Proposition~5.2), and every displayed decomposition closes to the stored link-scale predictors. Concept
indices are specific to one fit and have no fixed order (Section~5).

\begin{figure*}[!htbp]
  \centering
  \includegraphics[width=\textwidth]{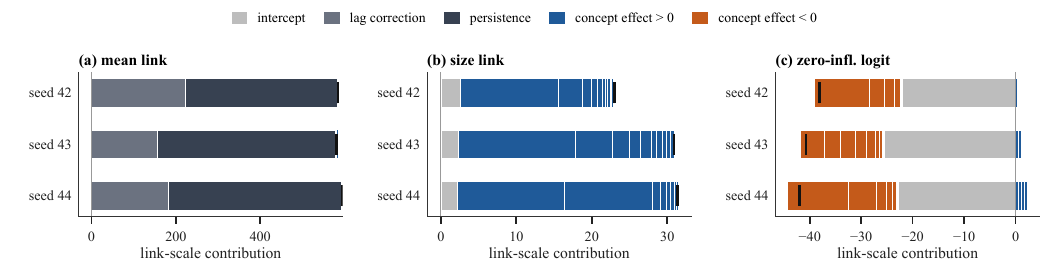}
  \caption{\textbf{The NYC forecast of Figure~2 in all three Full fits.} Each bar stacks the link-scale
  terms of one fit: intercept \(\widetilde b_p\), lag correction, persistence term (mean predictor only), and the
  zero-anchored effects \(D_{i,k,p}\), sorted by value; the black tick marks the total
  \(\eta_{i,p}\).}
  \Description{Three panels of horizontal stacked bars, one row per seed. Mean predictor: almost entirely lag
  correction and persistence. Size predictor: mostly positive concept contributions. Zero-inflation logit: a negative
  intercept plus negative concept contributions.}
  \label{fig:supp-nyc-seeds}
\end{figure*}

\begin{figure*}[!htbp]
  \centering
  \includegraphics[width=\textwidth]{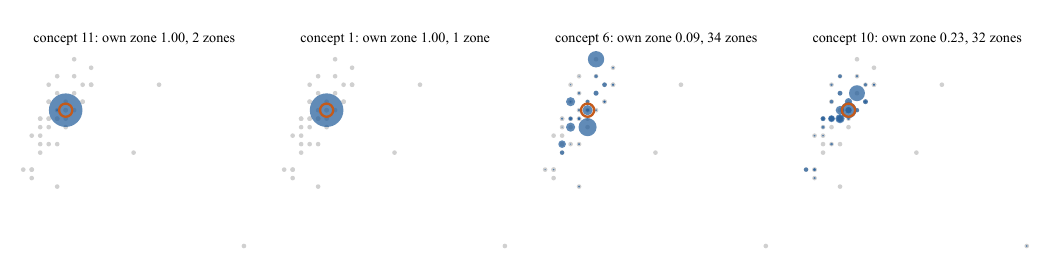}
  \caption{\textbf{Where four concepts of the NYC forecast look} (seed 42). Each dot is a taxi zone at
  its position on the 1-km grid (north up); blue dot area is proportional to the zone's source probability
  summed over lags; the orange ring marks the target zone. Grey dots are candidate zones with probability
  below \(10^{-3}\); panel titles give the target zone's own probability and the number of zones above
  \(10^{-3}\).}
  \Description{Four maps of the same zone layout. Concepts 11 and 1 have one large dot at the target
  zone. Concepts 6 and 10 have many small dots spread along the elongated zone layout.}
  \label{fig:supp-nyc-maps}
\end{figure*}

\paragraph{The NYC case across seeds.} \Cref{fig:supp-nyc-seeds} decomposes the forecast of Figure~2
in each fit. In all three, lag correction and persistence make up almost all of the mean predictor (concept
contributions add 1.58, 2.59, and 3.57 of about 584, 581, and 596 units), concept contributions make up most of the
size predictor (20.46, 28.55, and 29.23 of 22.99, 30.91, and 31.39), and the zero-inflation logit is so
negative that the zero-inflation probability is negligible. The split of these totals over concepts differs
between fits (\Cref{tab:supp-nyc}). \Cref{fig:supp-nyc-maps} places the source probabilities of four
concepts of seed 42 on the grid: concepts 11 and 1 draw almost only on the target zone itself (0.996,
almost all at lags of three and four hours, and 1.000, at four hours), whereas concepts 6 and 10 spread their
probability over 34 and 32 zones, mostly OD-flow origins.

\begin{figure*}[!htbp]
  \centering
  \includegraphics[width=\textwidth]{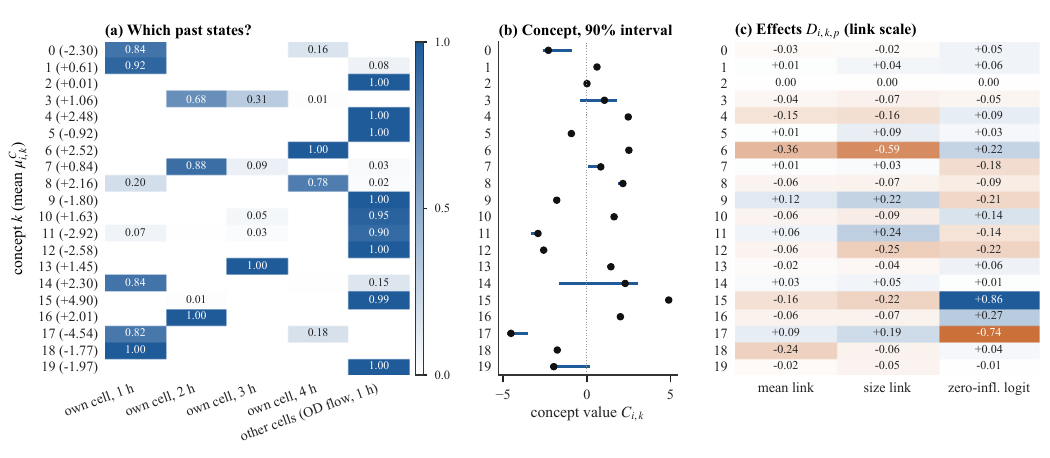}
  \caption{\textbf{Report of the prespecified DC case} (Full fit, seed 42; validation window starting at
  time step 1671, target cell 183; ZINB; concepts numbered from 0). Conditional distribution at
  posterior-mean weights and concept means: mean 2.08, standard deviation (SD) 1.83 trips. (a)~Source probabilities grouped
  into the cell's own states at lags 1--4\,h (counted from the forecast hour) and other cells reached
  through OD-flow edges (each row sums to one). (b)~Concept
  posterior (Equation~(5) of the paper): mean \(\mu^C_{i,k}\) (dot) and central 90\% interval
  of the mixture (bar). (c)~Zero-anchored effects \(D_{i,k,p}\) on the three predictors.}
  \Description{Three aligned panels with one row per concept (20 rows). Left: heat map of grouped source
  probability, most rows dominated by one group. Middle: concept means with mostly very short interval
  bars; concept 14 has a long bar. Right: heat map of small effects; the largest are concept 15 on the
  zero-inflation logit and concept 17.}
  \label{fig:supp-dc-case}
\end{figure*}

\begin{figure*}[!htbp]
  \centering
  \includegraphics[width=\textwidth]{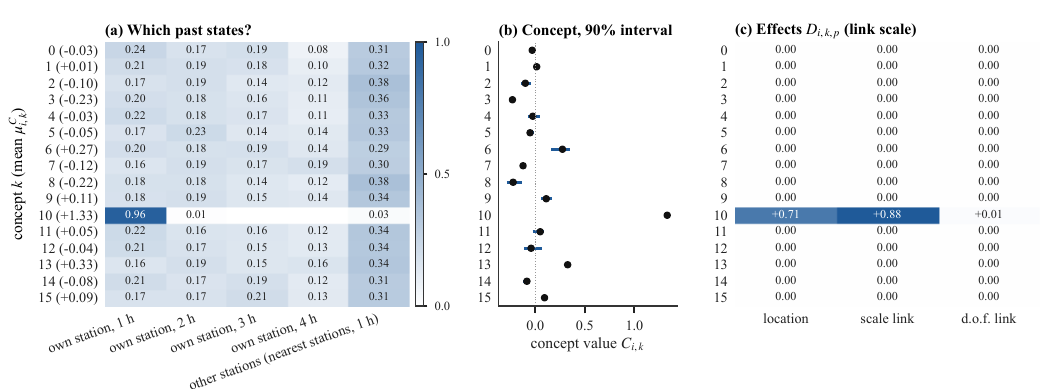}
  \caption{\textbf{Report of the prespecified Beijing case} (Full fit, seed 42; validation window starting
  at time step 26838, station 5; Student-\(t\) likelihood with location, scale predictor, and degrees-of-freedom
  predictor). Conditional distribution at posterior-mean weights and concept means: location 12.35, SD 6.28
  \(\mu\)g/m\(^3\) PM2.5. Panels as in \Cref{fig:supp-dc-case}; other stations are the 5 nearest. Of the 12
  states of the window, only the station's 4 latest are direct candidates; through the encoder they still
  carry information from the whole window. Effects below 0.005 in absolute value are printed as 0.00.}
  \Description{Three aligned panels with 16 concept rows. Left: source probabilities spread over own
  states and neighbor stations, except concept 10 with 0.96 on the station's latest state. Middle: narrow
  concept intervals. Right: all effects near zero except concept 10 on location and scale.}
  \label{fig:supp-beijing-case}
\end{figure*}

\paragraph{Prespecified DC and Beijing cases.} \Cref{fig:supp-dc-case,fig:supp-beijing-case} show the
reports of two validation cases fixed before inference (seed 42, middle of three validation windows
and middle of three targets). Unlike the stored
NYC report, these reports contain the full concept posterior, shown in panel~(b). The two cases show
different regimes. On DC, 14 of 20 concepts place more than 0.9 of their probability on one source
group and most concept intervals are narrow. Concept 14 is the exception: its mixture puts 0.84 on the
cell's own latest state (two routes, 0.81 and 0.04; component location 3.0) and 0.15 on another cell (location
\(-1.6\)), so its 90\% interval spans \([-1.65, 3.05]\). This is the
case described below Equation~(6) of the paper, in which \(\sigma^C_{i,k}\) reflects uncertainty
about which source was chosen. All DC effects at this case are small (\(|D_{i,k,p}|\le0.86\)); the concept
contributions sum to \(-0.93\), \(-0.83\), and \(+0.19\) on the three predictors, against intercepts of 1.50, 4.18,
and \(-9.75\). The case is not typical of the test period: 9 of its 20 concepts draw at least 0.9 on
other cells through OD flow, whereas over the test windows own states carry about 0.9
(\Cref{fig:supp-test-sources}). On Beijing, the sources of 15 concepts are spread over the station's own states and its
neighbors (no group above 0.38), and their effects are at most 0.003 in absolute value. Concept 10 puts
0.96 on the station's latest state and alone raises the location by 0.71 and the scale predictor by 0.88; the
location is otherwise carried by the intercept (0.59), the lag correction (3.42), and the persistence
term (7.63).

\begin{figure*}[!htbp]
  \centering
  \includegraphics[width=\textwidth]{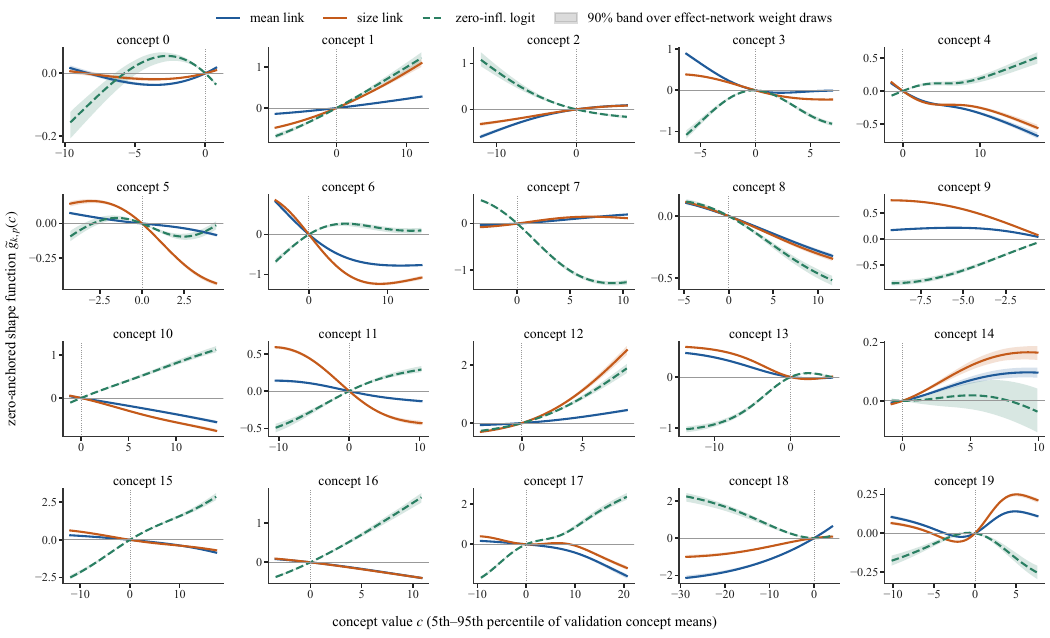}
  \caption{\textbf{Global shape functions of all 20 concepts of the DC fit} (seed 42). Lines: zero-anchored
  shape functions \(\widetilde g_{k,p}(c)=g_{k,p}(c)-g_{k,p}(0)\) at posterior-mean weights, over the 5th--95th
  percentile of the concept means of all targets in three validation windows; dotted vertical line: the
  anchor \(c=0\) where it lies in this range. Bands: pointwise 5\%--95\% range over 128 draws of the
  effect-network weights, with the concept value fixed; they describe weight uncertainty only, not latent or
  predictive intervals. The y-axes differ between panels.}
  \Description{A grid of 20 small line plots, one per concept, each with three curves for the mean predictor,
  size predictor, and zero-inflation logit and light uncertainty bands.}
  \label{fig:supp-dc-curves}
\end{figure*}

\begin{figure*}[!htbp]
  \centering
  \includegraphics[width=\textwidth]{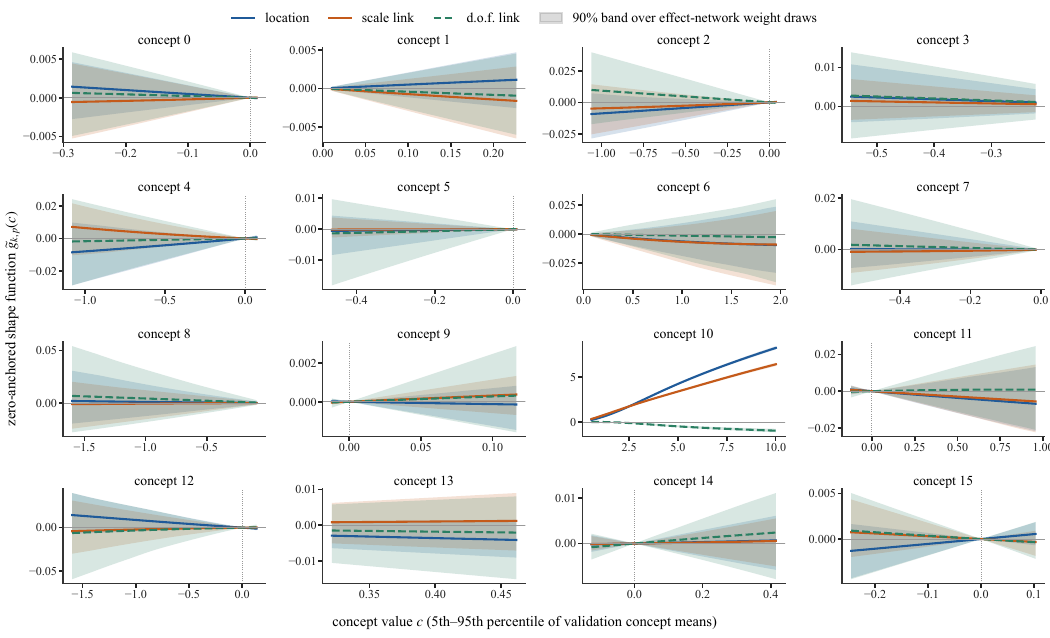}
  \caption{\textbf{Global shape functions of all 16 concepts of the Beijing fit} (seed 42), drawn as in
  \Cref{fig:supp-dc-curves} for the location, scale predictor, and degrees-of-freedom predictor. The y-axes differ
  between panels.}
  \Description{A grid of 16 small line plots. Concept 10 has large, increasing curves on location and scale;
  all other concepts have curves close to zero with bands that include zero.}
  \label{fig:supp-beijing-curves}
\end{figure*}

\paragraph{Global shape functions.} \Cref{fig:supp-dc-curves,fig:supp-beijing-curves} show what each
concept can do across its observed range, not only at one forecast. On DC, all 20 concepts have curves of
visible size, and the bands are narrow relative to the curves; eight concepts are monotone on all three
predictors, and the others change direction once or twice on at least one predictor. Several concepts move two predictors
in opposite directions (for example, concepts 3, 11, and 15), others in the same direction (concepts 1
and 12). On
Beijing, concept 10 is the only concept with effects clearly away from zero (up to about 8 on the location),
and the curves of the other 15 concepts stay within a few hundredths of zero, with bands that include
zero. The shapes describe the fitted networks; we do not assign
them meanings.

\begin{figure*}[!htbp]
  \centering
  \includegraphics[width=\textwidth]{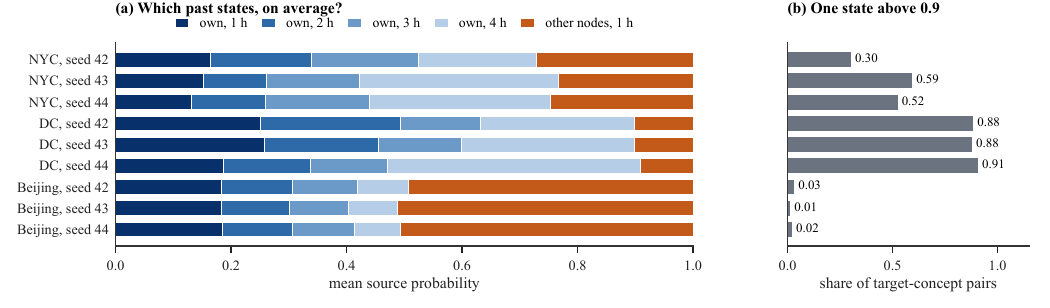}
  \caption{\textbf{Source choices over the test period} (all nine Full fits; all targets, concepts, and the
  24 test windows of the fidelity protocol). (a)~Mean source probability of the target node's own states at
  lags 1--4\,h and of other nodes (OD-flow edges on NYC and DC, the 5 nearest stations on Beijing; always
  the latest time step). On Beijing (\(T=12\)), only the four latest own states are direct candidates. (b)~Share of target--concept pairs in which a single encoded state receives more than 0.9.}
  \Description{Left: nine stacked horizontal bars. NYC and DC place most probability on the node's own states,
  with large shares at four hours; Beijing places about half on other stations. Right: bars of 0.30, 0.59,
  0.52 for NYC, about 0.88 to 0.91 for DC, and 0.01 to 0.03 for Beijing.}
  \label{fig:supp-test-sources}
\end{figure*}

\paragraph{Source choices over the test period.} \Cref{fig:supp-test-sources} summarizes source
probabilities over all 6240 (NYC), 8832 (DC), and 288 (Beijing) target--window pairs per fit. On DC, own
states carry about 0.9 of the probability, and in 88--91\% of target--concept pairs one state receives
more than 0.9: source choices are close to deterministic. NYC is in between (0.73--0.77 on own states;
30--59\% concentrated pairs). On Beijing, about half of the probability goes to other stations, and only
1--3\% of pairs are concentrated, consistent with the spread sources of the Beijing case above. The split
over lags varies across seeds (for example, the NYC share at four hours is 0.20, 0.34, and 0.31), another
instance of the seed dependence reported in Section~7.5.

\begin{figure*}[!htbp]
  \centering
  \includegraphics[width=\textwidth]{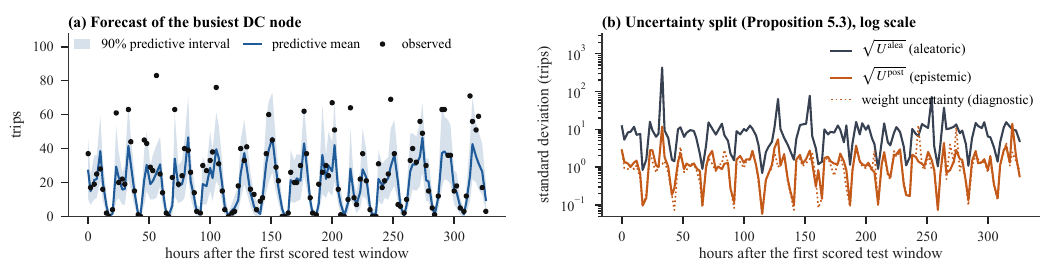}
  \caption{\textbf{Posterior predictive uncertainty over the test period for one DC node} (Full fit, seed 42; node
  with the highest mean count over the 128 scored test windows, which are spaced about 2.5\,h apart; 384
  joint draws of latent routes, concepts, and weights). (a)~Posterior predictive mean and central 90\% interval of the draws,
  with the observed counts. (b)~Monte Carlo estimates of the two terms of Proposition~5.3, as standard
  deviations on a log scale: \(\sqrt{U^{\mathrm{alea}}}\) from the mean of the conditional variances and
  \(\sqrt{U^{\mathrm{post}}}\) from the variance of the conditional means; dotted: the weight-uncertainty
  diagnostic of Section~5 (128 weight draws, concept means recomputed under each draw).}
  \Description{Left: a predictive band and mean that follow a daily cycle, with observed points mostly inside
  the band. Right: two log-scale lines; the aleatoric standard deviation is several times the posterior-induced standard deviation,
  with one spike of the aleatoric line near hour 33.}
  \label{fig:supp-dc-uncertainty}
\end{figure*}

\paragraph{Uncertainty over time.} \Cref{fig:supp-dc-uncertainty} shows the uncertainty part of the report
for the busiest DC node (node 218, mean 24.8 trips). The central 90\% interval of the joint draws covers
86.7\% of its observed counts. Aleatoric uncertainty dominates: the median share of the posterior-induced uncertainty
in the predictive variance is 2.2\% at this node and 0.68\% over all nodes and windows. At one window the
aleatoric estimate jumps to a standard deviation of 431 trips (median 7.8) because 3 of the 384 draws have
very large conditional variance (up to \(7.1\cdot10^7\)); Monte Carlo estimates of this term are therefore
sensitive to rare draws, as on NYC (Section~\ref{supp:fidelity}). The weight-uncertainty
diagnostic has the same order of magnitude as \(U^{\mathrm{post}}\) and exceeds it in total (ratio 1.46); as noted in
Section~5, the one-at-a-time diagnostics need not add up to \(U^{\mathrm{post}}\) and can exceed it.

\begin{figure*}[!htbp]
  \centering
  \includegraphics[width=\textwidth]{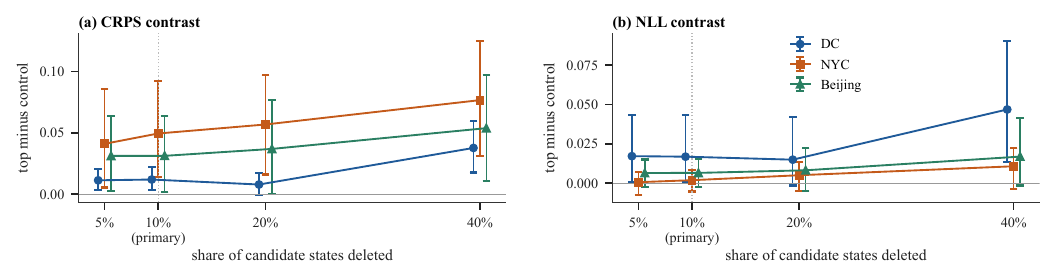}
  \caption{\textbf{Source deletion at all prespecified fractions} (encoded deletion, nine Full fits). Contrast
  of Section~7.4: loss after deleting the top-ranked share of candidate states minus loss after deleting
  matched control states (positive: top deletion hurts more), for conditional CRPS (a) and NLL (b) of the
  posterior-mean forward pass. Points: means; bars: 95\% percentile intervals from 5000 bootstrap resamples of
  the eight block means. The 10\% fraction is the one reported in the paper; markers are offset
  horizontally for legibility.}
  \Description{Two panels with three lines each over deletion fractions 5, 10, 20, and 40 percent. CRPS
  contrasts are positive throughout and grow with the fraction for NYC and Beijing. NLL contrasts are close to
  zero for NYC and Beijing and positive for DC.}
  \label{fig:supp-fidelity}
\end{figure*}

\paragraph{Source deletion at other fractions.} \Cref{fig:supp-fidelity} adds the three secondary fractions of
the frozen fidelity protocol (Section~\ref{supp:fidelity}) to the 10\% fraction of the paper. CRPS contrasts are positive at
all fractions on all three datasets, with intervals above zero except on DC at 20\% (lower bound
\(-0.0005\)); on NYC and Beijing they grow with the fraction. NLL contrasts exclude zero only on DC at 5, 10, and
40\%. The secondary fractions thus agree with the 10\% result: support for the posterior-mean report on
CRPS, and on NLL only for DC.

\clearpage
\bibliography{references}